\documentclass[times,review,10pt]{elsarticle}

\usepackage[
top=4.3cm,
right=4.8cm,
bottom=4.3cm,
left=4.8cm
]{geometry}

\usepackage{etoolbox}
\usepackage{amssymb}
\usepackage{amsmath}
\usepackage{pifont}
\usepackage{hyperref}
\hypersetup{hidelinks}
\usepackage{float}
\usepackage{booktabs}
\usepackage{multirow}
\usepackage{rotating}
\usepackage{threeparttable}
\usepackage{subcaption}
\usepackage[font=footnotesize]{caption}
\usepackage{color}

\newcommand{\cmark}{\ding{51}}
\newcommand{\xmark}{\ding{55}}

\journal{Pattern Recognition}

\makeatletter

\patchcmd{\pprintMaketitle}
{\Large\@title}
{{\fontsize{14}{16}\selectfont\@title}}
{}{}
\patchcmd{\MaketitleBox}
{\Large\@title}
{{\fontsize{14}{16}\selectfont\@title}}
{}{}

\patchcmd{\pprintMaketitle}
{\normalsize\elsauthors}
{{\fontsize{8}{10}\selectfont\elsauthors}}
{}{}
\patchcmd{\MaketitleBox}
{\normalsize\elsauthors}
{{\fontsize{8}{10}\selectfont\elsauthors}}
{}{}

\patchcmd{\@author}
{\normalsize}
{}
{}{}

\patchcmd{\pprintMaketitle}
{\footnotesize\itshape\elsaddress}
{{\fontsize{8}{10}\selectfont\itshape\elsaddress}}
{}{}
\patchcmd{\MaketitleBox}
{\footnotesize\itshape\elsaddress}
{{\fontsize{8}{10}\selectfont\itshape\elsaddress}}
{}{}

\makeatother

\begin{document}

\begin{frontmatter}




\title{GLP-Mamba: A Global-Local Mamba Architecture for Accurate Remote Photoplethysmography Estimation} 

\author[1]{Xianwei Zhang\fnref{eq1}}
\author[1]{Feng Qiao\fnref{eq1}}
\author[1]{Siwen Zhao}
\author[1]{Zhe Chen}

\author[1]{Xiaoting Xie}
\author[1]{Kang Ling}

\author[1]{Yujun Li\corref{cor1}}

\fntext[eq1]{These authors contributed equally to this work.}

\cortext[cor1]{Corresponding author. 
	E-mail address: liyujun@sdu.edu.cn (Yujun Li).}

\affiliation[1]{organization={School of Information Science and Engineering, Shandong University},
	city={Qingdao},
	postcode={266237},
	country={China}}

\begin{abstract}
Remote photoplethysmography (rPPG) is a non-contact technique for physiological measurement from facial videos. However, accurate estimation remains challenging because pulse signals inherently contain both stable long-term rhythms and short-term local variations, the latter being extremely subtle and easily corrupted by interference. The main difficulty therefore lies in jointly capturing these multi-scale dynamics while maintaining robustness to such disturbances.
To address this challenge, we propose GLP-Mamba\footnote[2]{The source code will be made publicly available upon acceptance at: \url{https://anonymous.4open.science/r/GLP-Mamba-696B}.}, a global–local Mamba-based framework for robust rPPG estimation, integrating the Twin-Path Mamba (TPM) and the Differential Motion Encoder (DME).
The TPM models long-term physiological rhythms through a global Mamba pathway and captures short-term local variations through a local convolutional pathway.
The DME enhances the input representation by adaptively fusing multi-scale temporal difference cues with spatial appearance features, thereby suppressing transient artifacts and preserving subtle pulse-related variations.
Experiments on multiple datasets demonstrate that GLP-Mamba achieves competitive intra-	and cross-dataset performance with lower theoretical computational cost, with the largest relative improvement reaching 24.8\%.

\end{abstract}


	
%
%
%
%


\end{frontmatter}


\section{Introduction}
\label{introduction}
Remote photoplethysmography (rPPG) has attracted increasing attention due to its ability to extract blood volume pulse (BVP) signals from facial videos in a non-contact manner. It shows great potential for applications in telemedicine and health monitoring~\cite{shi2019atrial,huang2023challenges}.
rPPG research has evolved from traditional signal processing methods to deep learning-based approaches. Early methods primarily relied on handcrafted signal processing techniques for rPPG extraction~\cite{ICA,CHROM,POS}.
With the rapid development of deep learning, CNNs, Transformers, and state space models such as Mamba~\cite{mamba} have been increasingly introduced into rPPG estimation. Compared with traditional handcrafted approaches, recent deep learning models, especially Transformer- and Mamba-based methods, enable stronger long-range temporal modeling in rPPG estimation~\cite{physmamba}. Despite the encouraging progress, robustly modeling the complex temporal characteristics of rPPG signals remains challenging, especially in unconstrained scenarios.

rPPG signals naturally exhibit dual temporal characteristics, with stable periodicity over long temporal windows and rapid local fluctuations and perturbations over short time scales~\cite{Lstc-rppg}. Therefore, accurate rPPG estimation requires not only capturing global periodic rhythms over extended temporal ranges, but also perceiving short-term local dynamics. However, most existing methods typically rely on a single temporal modeling pathway~\cite{efficientphys, MaKAN-Mixer, dualphysmamba, Rhythmmamba}, making it difficult to effectively balance global dependency modeling and local dynamic modeling. Methods biased toward global modeling tend to smooth short-term variations, whereas purely local modeling often lacks awareness of the overall periodic rhythm. As a result, jointly modeling and effectively fusing the global and local temporal characteristics of rPPG signals remains a key problem for accurate estimation.

Moreover, rPPG signals are inherently weak and highly susceptible to noise interference~\cite{zou2025rhythmformer}. In real-world scenarios, non-physiological factors such as motion, occlusion, and illumination changes can further interfere with temporal modeling, causing subtle local pulse variations at short time scales to be easily overwhelmed and making robust rPPG estimation more challenging. Suppressing noise while preserving short-term local pulse variations therefore remains a major challenge.

To address these challenges, we propose GLP-Mamba, a global--local Mamba architecture composed of a Twin-Path Mamba (TPM) and a Differential Motion Encoder (DME). 
Inspired by recent advances in dual-path Mamba architectures for multi-scale feature modeling in vision tasks~\cite{ji2025global, truong2025sc,liang2025gl}, we propose a TPM to address the difficulty of jointly modeling the long-range periodic rhythms and short-term local dynamics of rPPG signals. Specifically, TPM adopts a dual-path design, where a global Mamba branch captures long-range periodic dependencies and a local convolutional branch focuses on short-term temporal variations. Compared with RhythmMamba, which adopts a Mamba-centered temporal modeling architecture, TPM explicitly separates global dependency modeling and local temporal perception into two complementary branches and subsequently fuses their representations. This design directly corresponds to the global periodicity and local fluctuation characteristics of rPPG signals.
To address the susceptibility of weak rPPG signals to non-physiological interference, we further introduce a DME to enhance the input representation before temporal modeling. DME adaptively fuses RGB appearance features with multi-scale temporal difference cues, thereby suppressing motion artifacts and illumination interference while preserving subtle pulse-related variations that are intrinsically tied to cardiac activity.
Extensive experiments on multiple datasets demonstrate that GLP-Mamba achieves strong performance in both intra-dataset and cross-dataset evaluations.


The main contributions of this paper are summarized as follows:

(1) We propose GLP-Mamba, a novel global-local Mamba architecture for robust rPPG estimation. It effectively addresses the limitations of single-path temporal modeling by jointly capturing long-term periodicity and short-term dynamics.

(2) We design a TPM module that combines global Mamba for long-range dependencies and local convolution for short-term variations, enabling joint modeling of global periodic rhythms and fine-grained local temporal dynamics. A lightweight Distribution-Aware Gating (DAG) mechanism is further introduced to adaptively fuse the complementary representations in response to feature distribution shifts.

(3) We introduce a DME that fuses RGB features with multi-scale temporal differences to suppress motion artifacts while effectively capturing spatiotemporal variations.

(4) Extensive experiments demonstrate that GLP-Mamba achieves competitive performance in both intra-dataset and cross-dataset evaluations, while exhibiting a clear advantage in theoretical computational complexity as measured by MACs, indicating a favorable balance between model accuracy and computational complexity.


\section{Related Work}
\label{relatedwork}

\subsection{Remote Physiological Measurement}
\label{relatedworksub1}

Traditional rPPG methods recover physiological signals from subtle facial color variations in videos using handcrafted signal processing techniques, such as ICA, PCA, CHROM, and POS~\cite{ICA,PCA,CHROM,POS}. However, these methods rely on idealized assumptions, and their performance often degrades substantially in complex real-world scenarios.
With the advancement of deep learning, end-to-end approaches have gradually become mainstream in rPPG estimation. DeepPhys~\cite{DeepPhys} first introduced deep learning to the rPPG domain, and subsequent CNN-based methods, such as PhysNet~\cite{PhysNet} and TS-CAN~\cite{TS-CAN}, further improved spatiotemporal representation learning. However, due to the local nature of convolution operations, these methods remain limited in capturing long-range temporal dependencies, especially in long video sequences. To address this issue, Transformer-based methods were later introduced into the rPPG domain to enhance global temporal modeling~\cite{Lstc-rppg, li2025lst,zhang2026noise}. Although Transformers provide stronger long-range dependency modeling, their quadratic computational complexity leads to rapidly increasing costs when processing long videos, which limits their efficiency in practical applications.

More recently, state space models (SSMs) have emerged as an efficient alternative for long-sequence modeling. Among them, Mamba~\cite{mamba} achieves effective long-range dependency modeling with linear computational complexity, making it particularly suitable for rPPG tasks involving long facial video sequences~\cite{zhiyuan2025phys}. RhythmMamba~\cite{Rhythmmamba} was the first to introduce Mamba into the rPPG domain. MaKAN-Mixer~\cite{MaKAN-Mixer} further combines Mamba with Kolmogorov-Arnold Networks (KAN)~\cite{KAN}.

However, existing Mamba-based rPPG methods mainly focus on temporal sequence modeling within a unified representation, while the explicit decoupling of long-range rhythmic dependencies and short-term local fluctuations remains insufficiently explored.
Building on these advances, GLP-Mamba introduces a task-specific global-local Mamba architecture to better match the intrinsic dual-scale temporal characteristics of rPPG signals.


\subsection{Global-Local Mamba Temporal Modeling}    
\label{relatedworksub3}

Global-local modeling has recently been explored in Mamba-based architectures to enhance multi-scale sequence representation~\cite{fan2025fsmamba}. The core idea is to decouple temporal modeling into two complementary pathways, where the global branch emphasizes long-range dependencies and overall trends, while the local branch focuses on short-range details and rapid variations. Such a design has shown effectiveness in multiple domains, such as time series forecasting~\cite{fan2025fsmamba}, multimodal medical image super-resolution~\cite{ji2025global}, few-shot fault diagnosis~\cite{truong2025sc}, and low-light image enhancement~\cite{fu2025synergistic}.

The dual temporal characteristics of rPPG signals make global-local temporal modeling particularly suitable for this task, as accurate estimation requires jointly capturing long-range quasi-periodic rhythms and short-term local variations. Based on this observation, the proposed GLP-Mamba is designed as a dedicated global-local Mamba architecture for rPPG estimation.

\section{Methodology}
\label{Method}

\subsection{Overall Architecture}
\label{Method1}
\begin{figure}[h]
	\centering
	\includegraphics[width=\linewidth]{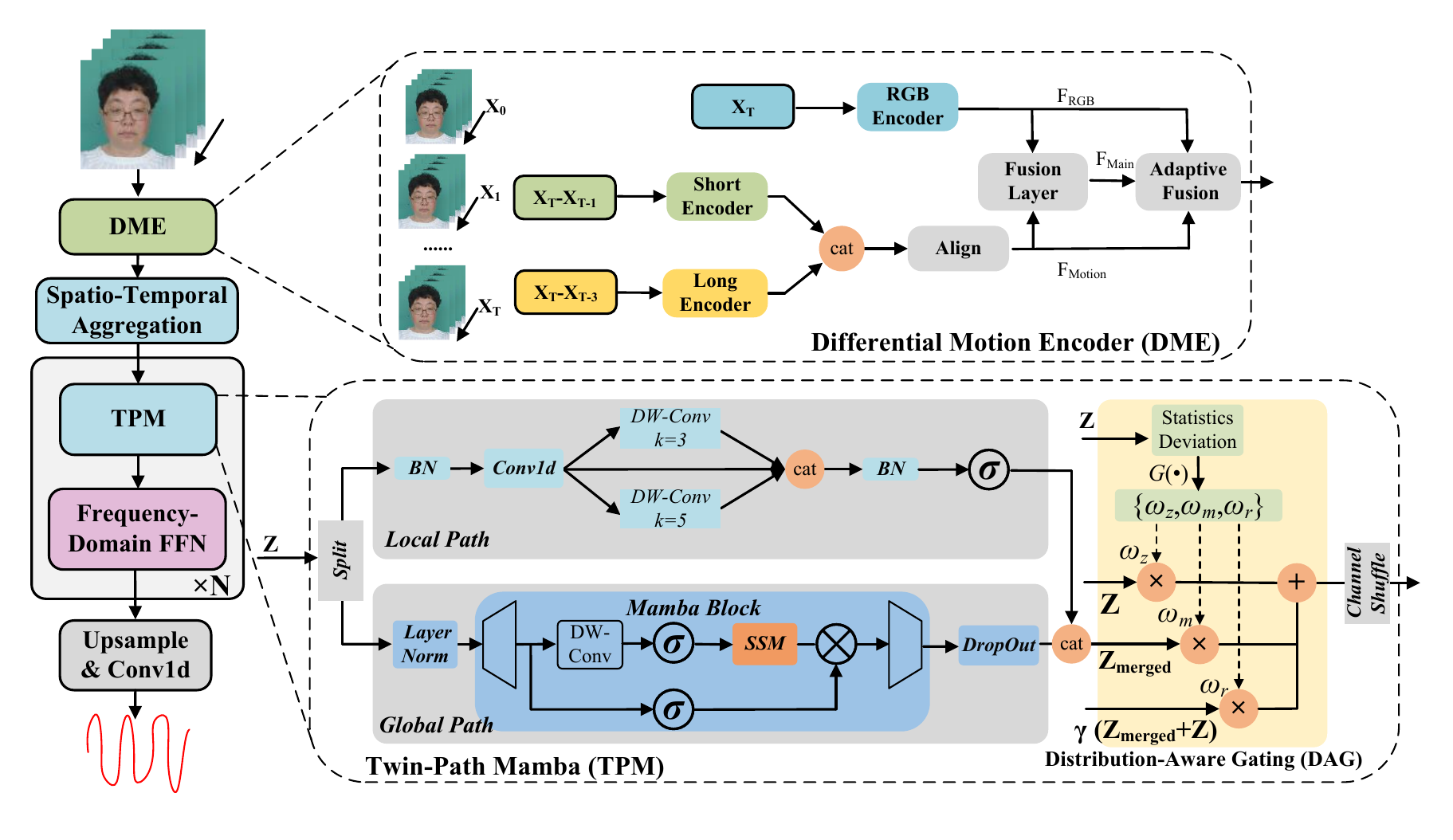}
	\caption{
		Overall framework of the proposed GLP-Mamba. DME integrates RGB and multi-scale temporal-difference features, while TPM combines global Mamba and local convolutional branches through DAG-based adaptive fusion. Here, $\mathbf{Z}$ and $\mathbf{Z}_{\mathrm{merged}}$ denote the input and concatenated global--local features, respectively. The symbols $\sigma$, $\times$, and $+$ denote activation, channel-wise multiplication, and element-wise addition, and the trapezoid denotes a linear layer.
		}
	\label{fig:frame}
\end{figure}

We propose GLP-Mamba, a global--local Mamba framework for robust rPPG estimation. As illustrated in Figure~\ref{fig:frame}, the model consists of four main components: a DME for multi-scale temporal feature encoding, a Spatio-Temporal Aggregation module for compact feature compression, a stack of Temporal Mamba Blocks for temporal modeling, and a signal reconstruction head for final rPPG waveform prediction.

Given an input video $\mathbf{X} \in \mathbb{R}^{B \times D \times 3 \times H \times W}$, where $B$ denotes the batch size, $D$ is the number of frames, and $H \times W$ represents the spatial resolution, the model outputs a predicted signal $\hat{\mathbf{y}} \in \mathbb{R}^{B \times D}$. The input video is first processed by the DME to extract frame-wise representations that encode both RGB appearance information and multi-scale temporal difference cues. To reduce computational complexity while retaining essential temporal information, a Spatio-Temporal Aggregation module is introduced to compress the feature sequence into a compact representation. The aggregated features are then fed into a series of Temporal Mamba Blocks for hierarchical temporal modeling. Each block contains a TPM-based temporal modeling sub-layer and a Frequency-Domain FFN sub-layer. In the TPM sub-layer, the input sequence is processed through a twin-path design, where a global Mamba branch captures long-range periodic dependencies and a local multi-scale temporal convolution branch models short-term variations. Finally, the refined temporal features are upsampled and projected to reconstruct the one-dimensional rPPG signal corresponding to the input video frames.


\subsection{Differential Motion Encoder}
\label{subsec:dme}

The quality of temporal modeling in Mamba largely depends on the informativeness of the input representation. Existing rPPG methods typically rely on either raw RGB videos~\cite{Physformer,physformer++} or temporal differences~\cite{DeepPhys,TS-CAN,Rhythmmamba}, which emphasize appearance and motion cues, respectively. To leverage both appearance and motion information, we design the DME to extract RGB features together with short-term and long-term temporal difference features, and then integrate them through adaptive residual weighting to produce spatiotemporally coupled representations for subsequent temporal modeling.

\textbf{Multi-scale Temporal Difference and Feature Encoding.}
Pulse-related temporal variations may manifest differently across short and long temporal spans. To capture both instantaneous changes and longer-range motion patterns, we construct two temporal difference sequences from the input video $\mathbf{X} \in \mathbb{R}^{B \times D \times 3 \times H \times W}$, where $B$ denotes the batch size, $D$ is the number of frames, and $H \times W$ represents the spatial resolution. At each time step $t \in [0, D-1]$, the short-term and long-term differences are defined as:
\begin{equation}
	\begin{aligned}
		\mathbf{X}_{\text{short}}(t) &= \mathbf{X}(t) - \mathbf{X}(t-1), \\
		\mathbf{X}_{\text{long}}(t) &= \mathbf{X}(t) - \mathbf{X}(t-3).
	\end{aligned}
	\label{eq:temporal_diff}
\end{equation}
For the initial frames, when $t-1<0$ or $t-3<0$, we use the first frame $\mathbf{X}(0)$ as a substitute so that the generated difference sequences have the same length as the original input. These temporal difference operations suppress static backgrounds and slowly varying illumination changes, thereby enhancing motion patterns relevant to physiological activity.

The RGB sequence and the two temporal difference sequences are then reshaped into $(B \cdot D)$ frame-level samples for efficient feature extraction with 2D convolutions. The three branches use lightweight 2D convolutional stems with a $7\times7$ convolution, batch normalization, ReLU activation, and $2\times2$ max pooling to produce frame-level features at a spatial resolution of $H/4 \times W/4$. In the RGB branch, an additional dropout layer is used after activation. The RGB branch extracts $d/2$ channels, while the Short-Diff and Long-Diff branches each extract $d/4$ channels, where $d$ is the output dimension of the DME. The three branch features are formulated as:
\begin{equation}
	\begin{aligned}
		\mathbf{F}_{\text{rgb}} &= \text{Conv}_{\text{rgb}}(\mathbf{X}) \in \mathbb{R}^{(BD) \times (d/2) \times (H/4) \times (W/4)}, \\
		\mathbf{F}_{\text{short}} &= \text{Conv}_{\text{short}}(\mathbf{X}_{\text{short}}) \in \mathbb{R}^{(BD) \times (d/4) \times (H/4) \times (W/4)}, \\
		\mathbf{F}_{\text{long}} &= \text{Conv}_{\text{long}}(\mathbf{X}_{\text{long}}) \in \mathbb{R}^{(BD) \times (d/4) \times (H/4) \times (W/4)}.
	\end{aligned}
	\label{eq:three_branch}
\end{equation}

To facilitate subsequent fusion, the two motion features are concatenated along the channel dimension and aligned to $d/2$ channels through a $1\times1$ convolution followed by batch normalization:
\begin{equation}
	\mathbf{F}_{\text{motion}} = \text{BN}(\text{Conv}_{1\times1}([\mathbf{F}_{\text{short}}, \mathbf{F}_{\text{long}}])) \in \mathbb{R}^{(BD) \times (d/2) \times (H/4) \times (W/4)},
	\label{eq:motion_fusion}
\end{equation}
where $[\cdot,\cdot]$ denotes channel-wise concatenation. This design allows short-term and long-term motion features to be integrated before fusion with the appearance branch. At this stage, we obtain two feature representations with matched dimensions: the appearance feature $\mathbf{F}_{\text{rgb}}$ and the motion feature $\mathbf{F}_{\text{motion}}$.

\textbf{Adaptive Feature Fusion.}
The appearance feature $\mathbf{F}{\text{rgb}}$ and the aligned motion feature $\mathbf{F}{\text{motion}}$ are concatenated along the channel dimension and passed through a fusion pathway consisting of a $5\times5$ convolution, batch normalization, ReLU activation, dropout, and $2\times2$ max pooling. This further reduces the spatial resolution to $H/8 \times W/8$ and yields the backbone feature $\mathbf{F}_{\text{main}} \in \mathbb{R}^{(BD) \times d \times (H/8) \times (W/8)}$.

To adaptively balance appearance and motion information, we introduce a residual weighting mechanism conditioned on global context. Specifically, global average pooling is first applied to the concatenated features, followed by a two-layer fully connected network and softmax normalization to predict adaptive weights $\mathbf{w} = [w_1, w_2]$ for the appearance and motion branches. Meanwhile, the two branch features are projected to $d$ channels through $1\times1$ convolutions and downsampled to the same spatial resolution as the main pathway. The final DME output is obtained by weighted residual fusion:
\begin{equation}
	\mathbf{F}_{\text{DME}} = \mathbf{F}_{\text{main}} + \sigma(\alpha)\cdot w_1 \cdot \mathcal{P}(\mathbf{F}_{\text{rgb}}) + \sigma(\beta)\cdot w_2 \cdot \mathcal{P}(\mathbf{F}_{\text{motion}}),
	\label{eq:adaptive_fusion}
\end{equation}
where $\mathcal{P}(\cdot)$ denotes the projection and downsampling operations, and $\alpha$ and $\beta$ are learnable scalar parameters constrained to $(0,1)$ by the sigmoid function $\sigma(\cdot)$ for stable training. This mechanism enables the DME to dynamically reweight appearance and motion features, producing more robust representations for subsequent temporal modeling.

\subsection{Spatio-Temporal Aggregation}
\label{sec:st_fusion}
To bridge the DME and the subsequent temporal modeling stage with low computational overhead, we introduce a spatiotemporal aggregation layer. First, the frame-wise features $\mathbf{F}_{\text{DME}} \in \mathbb{R}^{(BD) \times d \times (H/8) \times (W/8)}$ are reshaped back into the video format $\mathbb{R}^{B \times d \times D \times (H/8) \times (W/8)}$. A lightweight 3D convolution with kernel size $(2,5,5)$, stride $(2,1,1)$, and padding $(0,2,2)$ is applied to aggregate local spatiotemporal patterns, reducing the temporal length to $T=D/2$ while projecting the channels from $d$ to $C$, yielding $\mathbf{U} \in \mathbb{R}^{B \times C \times T \times (H/8) \times (W/8)}$. We then generate a spatial attention mask by applying a sigmoid function followed by spatial normalization, and use it to reweight $\mathbf{U}$. Finally, spatial mean pooling is applied to obtain a compact sequence representation. This is rearranged into $\mathbf{Z} \in \mathbb{R}^{B \times T \times C}$ to serve as the input for the subsequent Temporal Mamba Blocks.

%

\subsection{Temporal Mamba Block}
\label{sec:temporal_mamba_block}

After the DME and the subsequent spatio-temporal aggregation, we obtain a compact sequence representation $\mathbf{Z}\in\mathbb{R}^{B\times T\times C}$ for temporal modeling. Each Temporal Mamba Block follows a residual pre-normalization design. It first performs temporal modeling through a TPM-based multi-temporal processing strategy, and then applies a Frequency-Domain FFN sub-layer~\cite{Rhythmmamba} for feature transformation. The TPM is the core component of the block, which jointly models long-range periodic rhythms and short-term local dynamics through a dual-path architecture.

\textbf{Twin-Path Mamba.}
Given the input sequence $\mathbf{Z} \in \mathbb{R}^{B \times T \times C}$, the TPM first partitions it into a global branch and a local branch along the channel dimension, where the global branch occupies approximately half of the channels and is aligned to a multiple of 8 for implementation efficiency.
Specifically, the global branch dimension is defined as
	$C_g = 8\lfloor C/16 \rfloor$:
\begin{equation}
		\mathbf{Z}_{\text{global}} = \mathbf{Z}[:, :, :C_g], \quad
		\mathbf{Z}_{\text{local}} = \mathbf{Z}[:, :, C_g:].
	\label{eq:channel_split}
\end{equation}

The global branch captures long-range periodic dependencies using the Mamba state space model:
\begin{equation}
	\mathbf{Z}_{\text{global}}^{\text{out}} = \mathrm{Mamba}\big(\mathrm{LN}(\mathbf{Z}_{\text{global}})\big),
	\label{eq:global_mamba}
\end{equation}
while the local branch models short-term temporal variations by first applying channel reduction with a $1\times1$ temporal projection, followed by depthwise temporal convolutions with kernel sizes 3 and 5, and finally projecting the concatenated local features back to the original local dimension:
\begin{equation}
	\mathbf{Z}_{\text{local}}^{\text{out}} = \mathrm{Linear}\big(\mathrm{SiLU}(\mathrm{Concat}(\mathbf{F}_{\text{reduced}}, \mathbf{F}_{3}, \mathbf{F}_{5}))\big),
	\label{eq:local_conv}
\end{equation}
where $\mathbf{F}_{\text{reduced}}$ denotes the dimension-reduced feature obtained by a $1\times1$ convolution, and $\mathbf{F}_{3}$ and $\mathbf{F}_{5}$ are the outputs of depthwise convolutions with kernel sizes 3 and 5, respectively.


	To improve robustness under distribution shifts, we introduce a lightweight
	Distribution-Aware Gating (DAG) mechanism. The outputs of the global Mamba branch and the local temporal convolution branch are first concatenated as
	\begin{equation}
	\mathbf{Z}_{\text{merged}} =	\mathrm{Concat}(\mathbf{Z}_{\text{global}}^{\text{out}},\mathbf{Z}_{\text{local}}^{\text{out}})	\in \mathbb{R}^{B \times T \times C}.
	\label{eq:concat}
\end{equation}

	Given $\mathbf{Z}\in\mathbb{R}^{B\times T\times C}$,
	DAG computes the channel-wise mean $\boldsymbol{\mu}_B$
	and variance $\boldsymbol{v}_B$ over the batch and
	temporal dimensions. Their deviations from the
	running statistics $\bar{\boldsymbol{\mu}}$ and
	$\bar{\boldsymbol{v}}$, accumulated during training
	with momentum 0.1, determine the gating adjustment.
	During inference, the running statistics remain fixed,
	while current-batch statistics are recomputed only
	to adjust the fusion weights.
The normalized mean and variance deviations are computed as \(\Delta_{\mu} = (\boldsymbol{\mu}_B - \bar{\boldsymbol{\mu}})/(\sqrt{\bar{\boldsymbol{v}}}+\epsilon)\) and \(\Delta_{v} = (\boldsymbol{v}_B - \bar{\boldsymbol{v}})/(\bar{\boldsymbol{v}}+\epsilon)\), where \(\epsilon=10^{-5}\). These deviations are then fed into a lightweight gating network \(G(\cdot)\) to produce a bounded channel-wise adjustment vector:
	\begin{equation}
		\mathbf{r} = 1 + \mathrm{clip}\left(
		G([\Delta_{\mu},\Delta_{v}]),
		-0.15, 0.15\right), 
		\quad \mathbf{r}\in[0.85,1.15]^C.
		\label{eq:dag_adjustment}
	\end{equation}
	Here, \(G(\cdot)\) is implemented as a two-layer MLP with LayerNorm, ReLU, Dropout, and Tanh activation. This bounded adjustment prevents unstable fusion while allowing the model to adapt to feature distribution shifts.

The adjustment vector \(\mathbf{r}\) is used to modulate the fusion weights of three feature paths, including the merged global--local feature, the input residual, and their residual interaction. Let \(\boldsymbol{\theta}=[\theta_m,\theta_z,\theta_r]\) be a learnable fusion parameter vector, corresponding to the three feature paths. The base fusion weights are obtained by \([a_m,a_z,a_r]=\mathrm{Softmax}(\boldsymbol{\theta})\). The DAG-modulated fusion weights are computed as \(\boldsymbol{\omega}_m=a_m\mathbf{r}/\mathbf{s}\), \(\boldsymbol{\omega}_z=a_z(2-\mathbf{r})/\mathbf{s}\), and \(\boldsymbol{\omega}_r=a_r/\mathbf{s}\), where 
	\(\mathbf{s}=a_m\mathbf{r}+a_z(2-\mathbf{r})+a_r\) is the channel-wise normalization factor. 
	The fused TPM output is formulated as
	\begin{equation}
		\mathbf{Z}_{\text{fused}}=
		\boldsymbol{\omega}_m \odot \mathbf{Z}_{\text{merged}}
		+
		\boldsymbol{\omega}_z \odot \mathbf{Z}
		+
		\boldsymbol{\omega}_r \odot \gamma(\mathbf{Z}_{\text{merged}}+\mathbf{Z}),
		\label{eq:dag_fusion}
	\end{equation}
	where \(\odot\) denotes channel-wise multiplication and \(\gamma\) is a learnable residual scaling parameter.

Finally, a lightweight channel shuffle operation is applied to \(\mathbf{Z}_{\text{fused}}\) to promote cross-branch feature interaction, yielding the final TPM output.

\textbf{Block Formulation and Stacking.}
For the $n$-th Temporal Mamba Block, let $\mathbf{Z}^{(n)} \in \mathbb{R}^{B \times T \times C}$ denote its input. The block processes four temporally shifted sequences through the TPM and aggregates their outputs:
\begin{equation}
		\mathcal{T}(Z)=\operatorname{Agg}
		\left(\left\{\operatorname{TPM}(S_k(Z))\right\}_{k=0}^{3}\right).
\end{equation}

Here, $\ell=\lfloor T/4\rfloor$, and $S_k$ shifts the sequence left by $k\ell$ steps, retaining the original trailing values without circular shifting or zero padding. All four shifts share the TPM. For segment $i\in\{0,1,2,3\}$, $\operatorname{Agg}$ averages the aligned outputs from shifts $k=0,\ldots,i$, using segment $i-k$ from each shifted output. Any remaining positions retain the unshifted TPM output.

The block then applies a Frequency-Domain FFN for feature transformation. Formally,
\begin{equation}
	\hat{\mathbf{Z}}^{(n)} = \mathbf{Z}^{(n)} + \mathcal{T}\!\left(\mathbf{Z}^{(n)}\right),
	\label{eq:tmb_tpm}
\end{equation}
\begin{equation}
	\mathbf{Z}^{(n+1)} = \hat{\mathbf{Z}}^{(n)} + \mathrm{FFN}\!\left(\mathrm{LN}\!\left(\hat{\mathbf{Z}}^{(n)}\right)\right),
	\label{eq:tmb_ffn}
\end{equation}
where $\mathcal{T}(\cdot)$ denotes the complete TPM-based temporal modeling operation defined above, including the global Mamba branch, the local temporal convolution branch, DAG fusion, and channel shuffle, and $\mathrm{FFN}(\cdot)$ denotes the Frequency-Domain FFN~\cite{Rhythmmamba}.

We stack $N$ Temporal Mamba Blocks to progressively model long-range temporal dependencies:
\begin{equation}
	\mathbf{Z}^{(N)} = \mathcal{B}^{(N-1)} \circ \cdots \circ \mathcal{B}^{(1)} \circ \mathcal{B}^{(0)}(\mathbf{Z}^{(0)}),
	\label{eq:tmb_stack}
\end{equation}
where $\mathcal{B}^{(n)}(\cdot)$ denotes the $n$-th Temporal Mamba Block and $\mathbf{Z}^{(0)}=\mathbf{Z}$. In our implementation, the stacking depth is set to $N=24$.

The final representation $\mathbf{Z}^{(N)} \in \mathbb{R}^{B \times T \times C}$ is transposed to channel-first format and upsampled from $T=D/2$ back to the original temporal length $D$, followed by a $1\times1$ temporal convolution to generate the predicted rPPG signal $\hat{\mathbf{y}} \in \mathbb{R}^{B \times D}$.

\subsection{Training Objective}

We employ a hybrid temporal-frequency loss function~\cite{Rhythmmamba,yu2020autohr} for end-to-end training. The overall loss is formulated as
\begin{equation}
	L_{\text{total}} = \lambda_{time} L_{\text{time}} + \lambda_{freq} L_{\text{freq}},
	\label{eq:hybrid_loss}
\end{equation}
where the loss weights are set to $\lambda_{time}=0.2$ and $\lambda_{freq}=1.0$, following the temporal-frequency supervision setting in~\cite{Rhythmmamba,yu2020autohr}.

The temporal loss $L_{\text{time}}$ is defined as one minus the Pearson correlation coefficient between the predicted rPPG signal $\hat{S}$ and the ground-truth signal $S_{gt}$, where $T$ denotes the signal length:
\begin{equation}
	L_{\text{time}} =
	1 -
	\frac{
		\sum_{i=1}^{T} \left(\hat{S}_{i}-\bar{\hat{S}}\right)
		\left(S_{gt,i}-\bar{S}_{gt}\right)
	}{
		\sqrt{\sum_{i=1}^{T}\left(\hat{S}_{i}-\bar{\hat{S}}\right)^2}
		\sqrt{\sum_{i=1}^{T}\left(S_{gt,i}-\bar{S}_{gt}\right)^2}
	}.
	\label{eq:time_loss}
\end{equation}

The frequency loss $L_{\text{freq}}$ is computed as the cross-entropy loss between the PSD response of the predicted signal and the ground-truth HR index:
\begin{equation}
	L_{\text{freq}} =
	\mathrm{CE}\!\left(\mathrm{PSD}(\hat{S}), k^{*}\right),
	\quad
	k^{*}=\mathop{\arg\max}_{k}\mathrm{PSD}(S_{gt})_k,
	\label{eq:freq_loss}
\end{equation}

where $\mathrm{PSD}(\cdot)$ denotes the power spectral density, and $k^{*}$ is the dominant HR index derived from the ground-truth signal. In our implementation, the PSD response is computed via FFT over the BPM range of $[45,150)$ and normalized by the sum of all frequency responses within this range before the cross-entropy computation.


\section{Experimental Settings}
\label{sec:experiments}
\subsection{Datasets and Metrics}

We evaluate the proposed method on three public benchmark datasets: PURE~\cite{PURE}, UBFC-rPPG~\cite{UBFC}, and MMPD~\cite{MMPD}. Compared with PURE and UBFC-rPPG, MMPD is a relatively larger-scale and more challenging dataset, with broader variations in skin tone, motion, and lighting conditions.

\textbf{PURE:} Contains 60 one-minute videos from 10 subjects recorded under six controlled motion scenarios, including steady, talking, translation, and rotation, at 640×480 pixels and 30 fps. Ground-truth pulse signals were synchronously recorded using a finger-clip pulse oximeter.

\textbf{UBFC-rPPG:} Contains 42 videos from 42 subjects recorded in a stationary setting at 640×480 resolution and 30 fps, each lasting about 60 seconds. Ground-truth PPG signals were synchronously collected using a transmissive pulse oximeter.

\textbf{MMPD:} Collected using mobile devices from 33 participants with diverse skin tones across various lighting and motion conditions. We use the mini-MMPD version for comparability with existing work.

To comprehensively evaluate model performance, we adopt five standard metrics: Mean Absolute Error (MAE), Root Mean Square Error (RMSE), Mean Absolute Percentage Error (MAPE), Pearson correlation coefficient ($\rho$), and Signal-to-Noise Ratio (SNR).

%

\subsection{Implementation Details}
We establish a unified evaluation platform based on the PyTorch framework and the open-source rPPG toolbox~\cite{toolbox}, ensuring that all comparison methods are implemented under the same code framework for fair comparison. 
The preprocessing pipeline is as follows. Face detection is performed on the first frame using the OpenCV Haar Cascade detector with an enlarged bounding box (coefficient 1.5), and the same bounding box is applied to all subsequent frames to avoid temporal jitter. The cropped face region is resized to \(128\times128\) pixels and z-score standardized. Each video is segmented into non-overlapping clips of 160 frames at 30\,Hz.
All experiments were conducted on a workstation equipped with an NVIDIA RTX 3090 GPU. The model was trained for 30 epochs with a batch size of 8 and an initial learning rate of $1.5\times10^{-4}$. 
For reproducibility, the random seed is fixed to 100 for all random number generators. The key hyperparameters are summarized in Table~\ref{tab:hyperparameter_settings}, where $\alpha$, $\beta$, and $\gamma$ denote learnable parameters and the listed values indicate their initial values.

\begin{table}[!t]
	\centering
	\caption{Key hyperparameter settings.}
	\label{tab:hyperparameter_settings}
	\setlength{\tabcolsep}{6pt}
	\renewcommand{\arraystretch}{0.70}
	\begin{tabular}{lcc}
		\toprule
		Hyperparameter & Symbol & Value \\
		\midrule
		Number of GLP-Mamba blocks & $N$ & 24 \\
		Channel dimension & $C$ & 96 \\
		MLP expansion ratio & -- & 2 \\
		Stochastic depth rate & -- & 0.1 \\
		Learnable DME residual weights (init.) & $\alpha, \beta$ & 0.5, 0.5 \\
		Learnable residual scaling (init.) & $\gamma$ & 0.5 \\
		Momentum for running statistics in DAG & -- & 0.1 \\
		Loss weights                 & $\lambda_{time}, \lambda_{freq}$   & 0.2, 1.0   \\
		Random seed & -- & 100 \\
		\bottomrule
	\end{tabular}
\end{table}

\section{Results and Analysis}
\label{sec:Results}

\subsection{Intra-Dataset Evaluation}
\label{sec:intra}
To validate the effectiveness of the proposed model, intra-dataset experiments were conducted on the PURE~\cite{PURE}, UBFC-rPPG~\cite{UBFC}, and MMPD~\cite{MMPD} datasets.

Evaluation settings for PURE and UBFC-rPPG.
For the PURE dataset, we follow the split protocol in ~\cite{vspetlik2018visual,lu2021dual}, using the first 60\% of samples in the original order for training and the remaining 40\% for testing. For the UBFC-rPPG dataset, we follow the setting in ~\cite{song2021pulsegan,lu2021dual}, using the first 30 samples for training and the next 12 samples for testing.

Evaluation settings for MMPD.
To evaluate the method on a large-scale dataset, following~\cite{Rhythmmamba, zou2025rhythmformer}, the MMPD dataset was divided into training, validation, and testing sets at a ratio of 7:1:2 according to the ordered subject IDs. The resulting three subsets are strictly subject-disjoint, consistent with existing works adopting the same protocol.

\begin{table}[!htbp]
	\centering
	\caption{Intra-dataset evaluation results on PURE, UBFC-rPPG, and MMPD. The best results are highlighted in \textbf{bold}, and the second-best results are \underline{underlined}. In case of ties, only our method is emphasized for clarity.}
	\label{tab:intra_dataset}
	\normalsize
	\renewcommand{\arraystretch}{0.70}
	\setlength{\tabcolsep}{1pt}
		\begin{tabular}{lccccccccc}
			\toprule
			\multirow{2}{*}{Method} & \multicolumn{3}{c}{PURE} & \multicolumn{3}{c}{UBFC-rPPG} & \multicolumn{3}{c}{MMPD} \\
			\cmidrule(lr){2-4} \cmidrule(lr){5-7} \cmidrule(lr){8-10}
			& MAE$\downarrow$ & RMSE$\downarrow$ & $\rho$$\uparrow$ & MAE$\downarrow$ & RMSE$\downarrow$ & $\rho$$\uparrow$ & MAE$\downarrow$ & RMSE$\downarrow$ & $\rho$$\uparrow$ \\
			\midrule
			HR-CNN~\cite{vspetlik2018visual}         & 1.84 & 2.37 & 0.98 & 4.90  & 5.89 & 0.64 & -    & -    & -    \\
			SynRhythm~\cite{Synrhythm}      & 2.71 & 4.86 & 0.98 & 5.59 & 6.82 & 0.72 & -    & -    & -    \\
			DeepPhys~\cite{DeepPhys}       & 0.83 & 1.54 & 0.99 & 6.27 & 10.82& 0.65 & 22.27& 28.92& -0.03\\
			PhysNet~\cite{PhysNet}        & 2.10 & 2.60 & 0.99 & 2.95 & 3.67 & 0.97 & 4.80 & 11.80& 0.60 \\
			Meta-rPPG~\cite{meta-rPPG}      & 2.52 & 4.63 & 0.98 & 5.97 & 7.42 & 0.53 & -    & -    & -    \\
			TS-CAN~\cite{TS-CAN}         & 2.48 & 9.01 & 0.92 & 1.70 & 2.72 & 0.99 & 9.71 & 17.22& 0.44 \\
			DeeprPPG~\cite{DeeprPPG}       & 0.28 & 0.43 & 0.99 & 0.67 & 1.70 & 0.99 & -    & -    & -    \\
			PulseGAN~\cite{song2021pulsegan}       & 2.28 & 4.29 & 0.99 & 1.19 & 2.10 & 0.98 & -    & -    & -    \\
			Dual-GAN~\cite{lu2021dual}       & 0.82 & 1.31 & 0.99 & \textbf{0.44} & 0.67 & 0.99 & -    & -    & -    \\
			PhysFormer~\cite{Physformer}     & 1.10 & 1.75 & 0.99 & 0.50 & 0.71 & 0.99 & 11.99& 18.41& 0.18 \\
			TFA-PFE~\cite{TFA-PFE}        & 1.44 & 2.50 & -    & 0.76 & 1.62 & -    & -    & -    & -    \\
			SINC~\cite{SINC}           & 0.61 & 1.84 & 0.99 & 0.59 & 1.83 & 0.99 & -    & -    & -    \\
			EfficientPhys~\cite{efficientphys}  & 1.33 & 5.99 & 0.97 & 1.14 & 1.81 & 0.99 & 13.47& 21.32& 0.21 \\
			PhysMamba~\cite{physmamba}          & 1.10 & 1.75 & 0.99 & 0.50 & 0.71 & 0.99 & --   & --   & --    \\
			RhythmMamba~\cite{Rhythmmamba}        & 0.23 & 0.34 & 0.99 & 0.50 & 0.75 & 0.99 & 3.16 & 7.27 & 0.84  \\
			MaKAN-Mixer~\cite{MaKAN-Mixer}   & 0.25 & 0.40 & 0.99 & \underline{0.45} & \underline{0.66} & 0.99 & 3.09 & \underline{6.25} & \textbf{0.89}  \\
			DualPhysMamba~\cite{dualphysmamba}    & \underline{0.18} & \underline{0.31} & 0.99 & \underline{0.45} & 0.73 & 0.99 & \textbf{2.83} & \textbf{6.17} & 0.89  \\
			Ours   & \textbf{0.15} & \textbf{0.29} & \textbf{0.99} & 0.49 & \textbf{0.64} & \textbf{0.99} & \underline{3.08} & 6.50 & \underline{0.88}  \\
			\bottomrule
		\end{tabular}
\end{table}

Table~\ref{tab:intra_dataset} presents the intra-dataset evaluation results on the PURE, UBFC-rPPG, and MMPD datasets.

Overall, the proposed method achieves strong performance across the three benchmark datasets. Compared with the CNN-based methods DeepPhys~\cite{DeepPhys} and PhysNet~\cite{PhysNet} and the Transformer-based method PhysFormer~\cite{Physformer}, our method achieves lower MAE and RMSE across the three datasets.
Compared with recent Mamba-based baselines, including RhythmMamba~\cite{Rhythmmamba}, MaKAN-Mixer~\cite{MaKAN-Mixer}, and DualPhysMamba~\cite{dualphysmamba}, our method achieves competitive error and correlation results across multiple datasets.
In particular, on the PURE dataset, our method reduces the MAE from 0.18 to 0.15 and the RMSE from 0.31 to 0.29 (improvements of 16.7\% and 6.5\%, respectively). On the UBFC-rPPG dataset, our method achieves the lowest RMSE of 0.64~bpm.
Notably, on the more challenging MMPD dataset, our method ranks second with an MAE of 3.08~bpm, remaining within 8.8\% of the best result. This gap may reflect stronger motion interference and greater skin-tone and illumination variability in MMPD.
Overall, these results demonstrate competitive performance across datasets, while highlighting the need for further improvements under challenging conditions.
To further assess training stability, we repeated the three intra-dataset experiments using five random seeds. The main comparison table reports seed 100, consistent with the original protocol, while the five-run means, standard deviations, and 95\% confidence intervals are provided in \ref{app:multi_seed}.

\begin{figure}[t]
	\centering
	\renewcommand{\arraystretch}{0.70}
	\begin{tabular}{ccc}
		\includegraphics[width=0.30\linewidth]{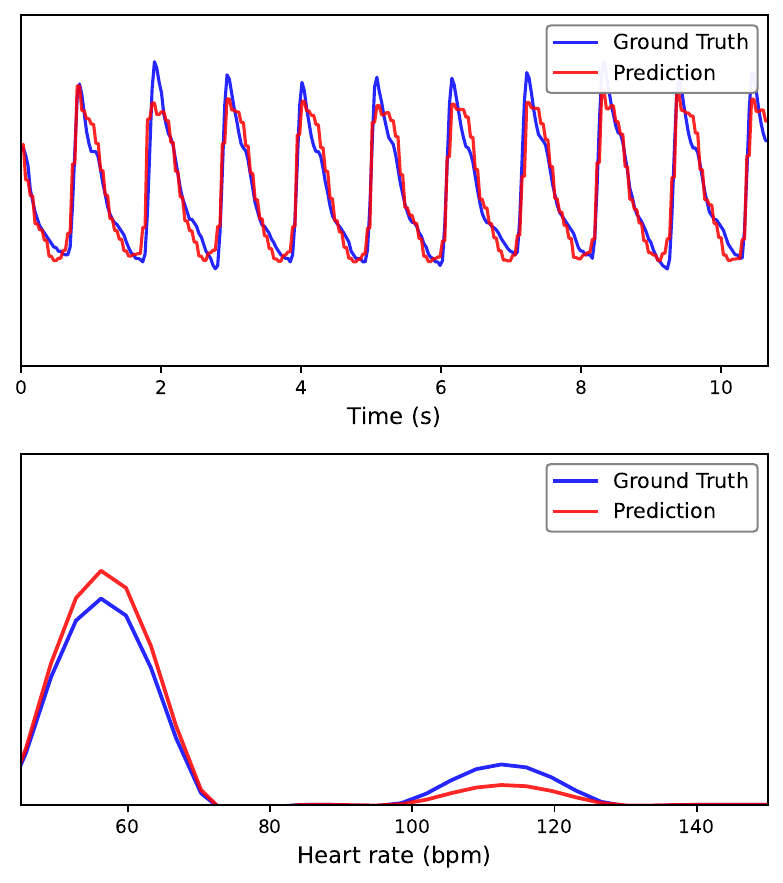} &
		\includegraphics[width=0.30\linewidth]{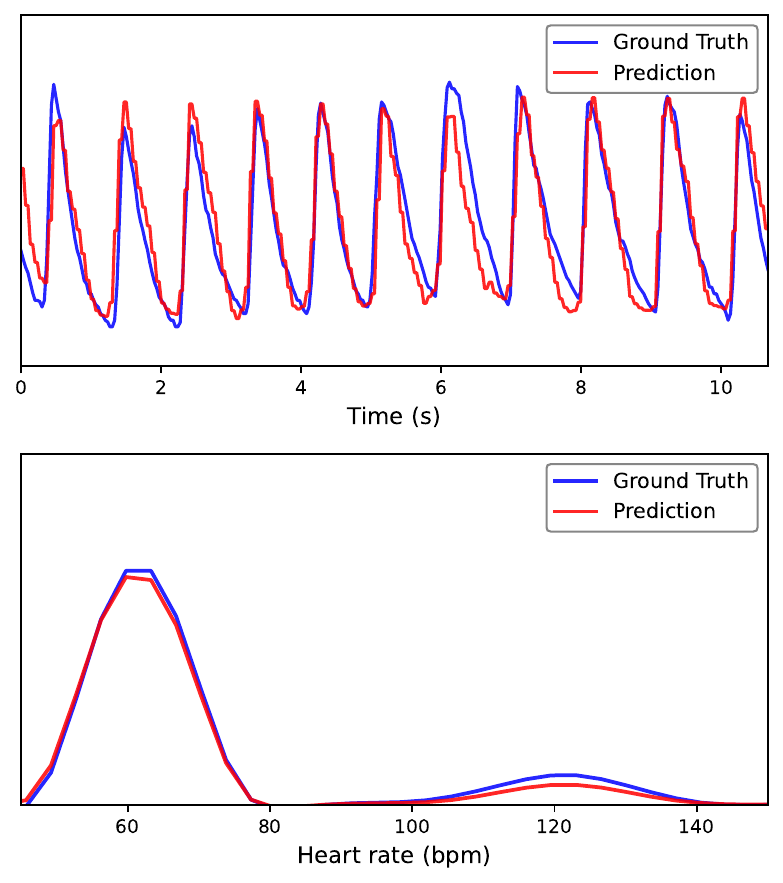} &
		\includegraphics[width=0.30\linewidth]{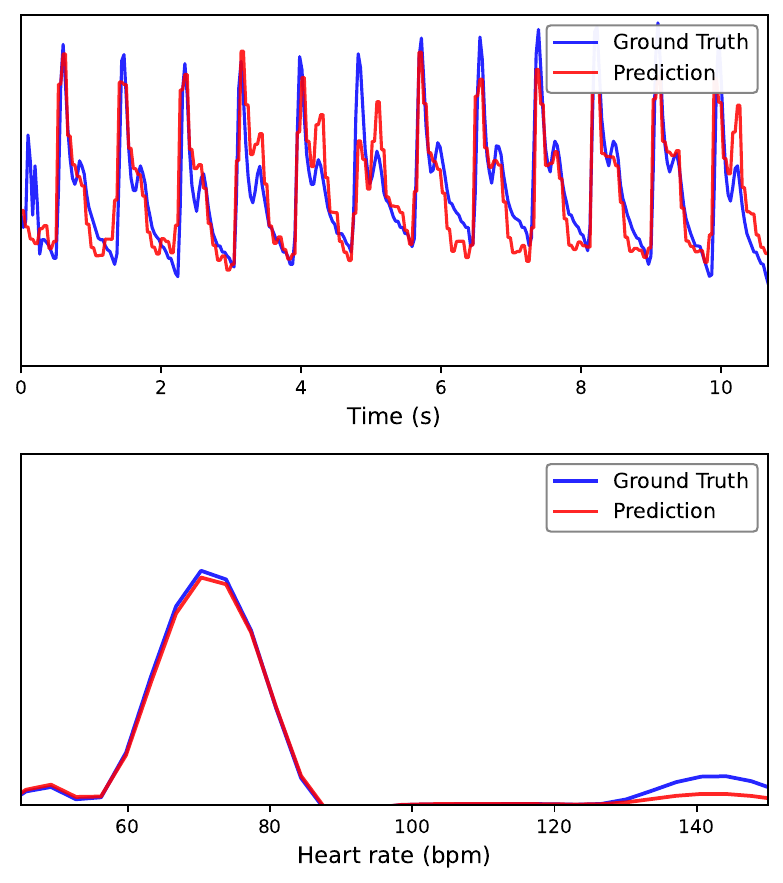} \\
		{\footnotesize (a) PURE} &
		{\footnotesize (b) UBFC-rPPG} &
		{\footnotesize (c) MMPD}
	\end{tabular}
	\caption{Visualization of rPPG predictions on PURE, UBFC-rPPG, and MMPD datasets. Each column shows time-domain signal comparisons (top) and power spectral density comparisons (bottom), demonstrating waveform consistency and dominant frequency accuracy across datasets.}
	\label{fig:psd_mmpd_time_example}
\end{figure}

Additionally, we visualize the signal reconstruction quality by showing predicted pulse signals in the time and frequency domains. As shown in Fig.~\ref{fig:psd_mmpd_time_example}, the predicted signals exhibit strong agreement with the ground truth, accurately capturing the characteristic peaks and variations of the original rPPG waveform. This further demonstrates the effectiveness of our model in rPPG signal reconstruction.

\subsection{Cross-Dataset Evaluation}
\label{sec:cross}

To evaluate the cross-dataset generalization capability of the model, we follow the protocol in ~\cite{toolbox} for cross-dataset evaluation. Specifically, we train models on PURE and UBFC-rPPG datasets separately and then test on the other datasets. For each training dataset, we use the first 80\% for training and the remaining 20\% for validation. This setup produces 4 cross-dataset evaluation combinations: training on PURE and testing on UBFC-rPPG and MMPD, as well as training on UBFC-rPPG and testing on PURE and MMPD.

\begin{table}[h]
	\centering
	\caption{Cross-dataset results for models trained on UBFC-rPPG and tested on PURE.}
	\label{tab:cross_ubfc_to_pure}
	\normalsize
	\renewcommand{\arraystretch}{0.70}
	\setlength{\tabcolsep}{5pt}
	\begin{tabular}{lccccc}
		\toprule
		Method & MAE$\downarrow$ & RMSE$\downarrow$ & MAPE$\downarrow$ & $\rho\uparrow$ & SNR$\uparrow$ \\
		\midrule
		ICA~\cite{ICA} & 4.77 & 16.07 & 4.47 & 0.72 & 5.24 \\
		CHROM~\cite{CHROM} & 5.77 & 14.93 & 11.52 & 0.81 & 4.58 \\
		LGI~\cite{LGI} & 4.61 & 15.38 & 4.96 & 0.77 & 4.50 \\
		POS~\cite{POS} & 3.67 & 11.82 & 7.25 & 0.88 & 6.87 \\
		\midrule
		DeepPhys~\cite{DeepPhys} & 5.54 & 18.51 & 5.32 & 0.66 & 4.40 \\
		PhysNet~\cite{PhysNet} & 8.06 & 19.71 & 13.67 & 0.61 & 6.68 \\
		TS-CAN~\cite{TS-CAN} & 3.69 & 13.80 & 3.39 & 0.82 & 5.26 \\
		PhysFormer~\cite{Physformer} & 12.92 & 24.36 & 23.92 & 0.47 & 2.16 \\
		EfficientPhys~\cite{efficientphys} & 5.47 & 17.04 & 5.40 & 0.71 & 4.09 \\
		Spiking-Phys~\cite{Spiking-PhysFormer} & 3.83 & --- & 5.70 & 0.83 & --- \\
		RhythmMamba~\cite{Rhythmmamba} & 1.98 & 6.51 & 3.59 & 0.96 & 8.94 \\
		MaKAN-Mixer~\cite{MaKAN-Mixer} & 0.71 & 1.62 & --- & 0.99 & --- \\
		DualPhysMamba~\cite{dualphysmamba} & \underline{0.63} & \underline{1.13} & \underline{0.93} & 0.99 & \underline{10.84} \\
		Ours & \textbf{0.54} & \textbf{0.85} & \textbf{0.81} & \textbf{0.99} & \textbf{10.88} \\
		\bottomrule
	\end{tabular}
\end{table}

\begin{table}[h]
	\centering
	\caption{Cross-dataset results for models trained on PURE and tested on UBFC-rPPG.}
	\label{tab:cross_pure_to_ubfc}
	\normalsize
	\renewcommand{\arraystretch}{0.73}
	\setlength{\tabcolsep}{5pt}
	\begin{tabular}{lccccc}
		\toprule
		Method & MAE$\downarrow$ & RMSE$\downarrow$ & MAPE$\downarrow$ & $\rho\uparrow$ & SNR$\uparrow$ \\
		\midrule
		ICA~\cite{ICA} & 16.00 & 25.65 & 15.35 & 0.44 & -9.91 \\
		CHROM~\cite{CHROM} & 4.06 & 8.83 & 3.84 & 0.89 & -2.96 \\
		LGI~\cite{LGI} & 15.80 & 28.55 & 14.70 & 0.36 & -8.15 \\
		POS~\cite{POS} & 4.08 & 7.72 & 3.93 & 0.92 & -2.39 \\
		\midrule
		DeepPhys~\cite{DeepPhys} & 1.21 & 2.90 & 1.42 & 0.99 & 1.74 \\
		PhysNet~\cite{PhysNet} & 0.98 & 2.48 & 1.12 & 0.99 & 1.09 \\
		TS-CAN~\cite{TS-CAN} & 1.30 & 2.87 & 1.50 & 0.99 & 1.49 \\
		PhysFormer~\cite{Physformer} & 1.44 & 3.77 & 1.66 & 0.98 & 0.18 \\
		EfficientPhys~\cite{efficientphys} & 2.07 & 6.32 & 2.10 & 0.94 & -0.12 \\
		Spiking-Phys~\cite{Spiking-PhysFormer} & 2.80 & --- & 2.81 & 0.95 & --- \\
		RhythmMamba~\cite{Rhythmmamba} & 0.95 & 1.83 & 1.04 & 0.99 & 6.35 \\
		MaKAN-Mixer~\cite{MaKAN-Mixer} & \underline{0.77} & \underline{1.41} & --- & 0.99 & --- \\
		DualPhysMamba~\cite{dualphysmamba} & 0.86 & 1.60 & \underline{0.89} & 0.99 & \underline{6.86} \\
		Ours & \textbf{0.77} & \textbf{1.13} & \textbf{0.83} & \textbf{0.99} & \textbf{6.92} \\
		\bottomrule
	\end{tabular}
\end{table}

\begin{table}[h]
	\centering
	\caption{Cross-dataset results for models trained on UBFC-rPPG and PURE and tested on MMPD.}
	\label{tab:cross_mmpd}
	\normalsize
	\renewcommand{\arraystretch}{0.70}
	\setlength{\tabcolsep}{5pt}
	\begin{tabular}{lcccccc}
		\toprule
		\multirow{2}{*}{Method} & \multirow{2}{*}{Train set} & \multicolumn{5}{c}{MMPD} \\
		\cmidrule(lr){3-7}
		& & MAE$\downarrow$ & RMSE$\downarrow$ & MAPE$\downarrow$ & $\rho\uparrow$ & SNR$\uparrow$ \\
		\midrule
		
		ICA~\cite{ICA} & --- & 18.57 & 24.28 & 20.85 & 0.00 & -13.84 \\
		CHROM~\cite{CHROM} & --- & 13.63 & 18.75 & 15.96 & 0.08 & -11.74 \\
		LGI~\cite{LGI} & --- & 17.02 & 23.28 & 18.92 & 0.04 & -13.15 \\
		POS~\cite{POS} & --- & 12.34 & 17.70 & 14.43 & 0.17 & -11.53 \\
		
		\midrule
		
		\multirow{2}{*}{DeepPhys~\cite{DeepPhys}}
		& UBFC & 17.50 & 25.00 & 19.27 & 0.05 & -11.72 \\
		& PURE & 16.92 & 24.61 & 18.54 & 0.05 & -11.53 \\
		
		\multirow{2}{*}{PhysNet~\cite{PhysNet}}
		& UBFC & 10.24 & 16.54 & 12.46 & 0.29 & -8.15 \\
		& PURE & 13.22 & 19.61 & 14.73 & 0.23 & -10.59 \\
		
		\multirow{2}{*}{TS-CAN~\cite{TS-CAN}}
		& UBFC & 14.01 & 21.04 & 15.48 & 0.20 & -10.18 \\
		& PURE & 13.94 & 21.61 & 15.14 & 0.20 & -9.94 \\
		
		\multirow{2}{*}{PhysFormer~\cite{Physformer}}
		& UBFC & 12.10 & 17.79 & 15.41 & 0.17 & -10.53 \\
		& PURE & 14.57 & 20.71 & 16.73 & 0.15 & -12.15 \\
		
		\multirow{2}{*}{EfficientPhys~\cite{efficientphys}}
		& UBFC & 13.78 & 22.25 & 15.15 & 0.09 & -9.13 \\
		& PURE & 14.03 & 21.62 & 15.32 & 0.17 & -9.95 \\
		
		\multirow{2}{*}{Spiking-Phys~\cite{Spiking-PhysFormer}}
		& UBFC & 14.15 & --- & 16.22 & 0.15 & --- \\
		& PURE & 14.57 & --- & 16.55 & 0.14 & --- \\
		
		\multirow{2}{*}{RhythmMamba~\cite{Rhythmmamba}}
		& UBFC & \underline{10.63} & \underline{17.14} & \underline{12.14} & \underline{0.34} & \underline{-8.28} \\
		& PURE & 10.44 & 16.70 & 12.25 & 0.36 & \textbf{-8.18} \\
		
		\multirow{2}{*}{DualPhysMamba~\cite{dualphysmamba}}
		& UBFC & --- & --- & --- & --- & --- \\
		& PURE & \underline{9.69} & \textbf{15.47} & \underline{11.08} & \textbf{0.44} & -8.71 \\
		
		\multirow{2}{*}{Ours}
		& UBFC & \textbf{9.69} & \textbf{16.31} & \textbf{11.76} & \textbf{0.41} & \textbf{-7.37} \\
		& PURE & \textbf{9.56} & \underline{15.89} & \textbf{11.06} & \underline{0.40} & \underline{-8.20} \\
		\bottomrule
	\end{tabular}
\end{table}

\begin{figure}[h]
	\centering
	
	\begin{subfigure}[b]{0.24\linewidth}
		\centering
		\includegraphics[width=\linewidth]{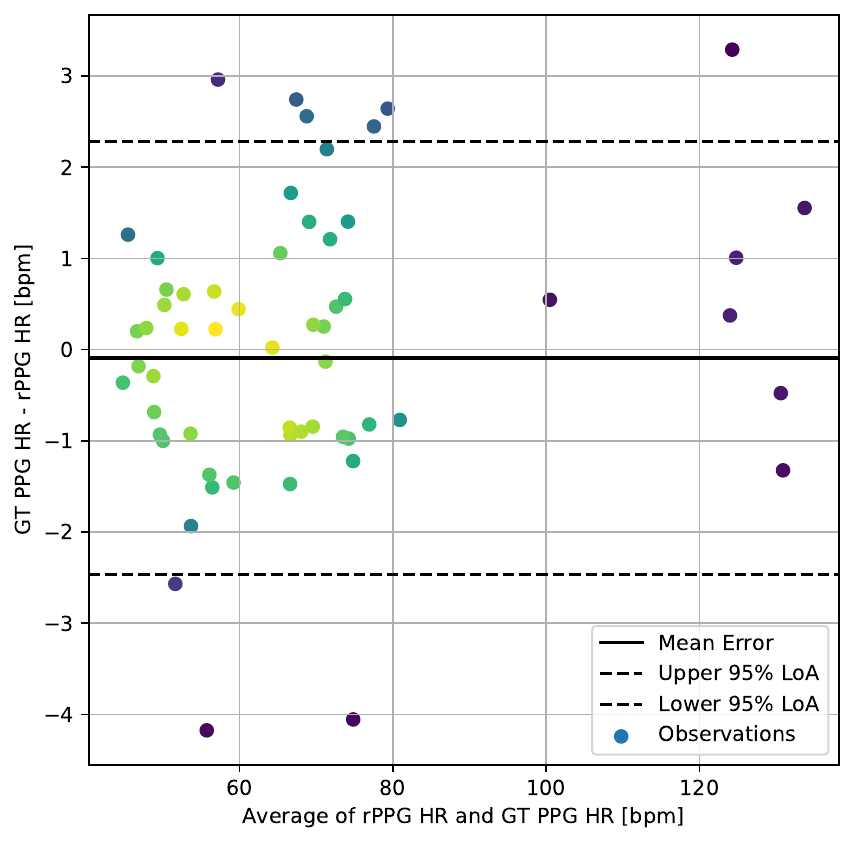}
		\caption{}
		\label{fig:cross_ba_ubfc2pure}
	\end{subfigure}
	\hfill
	\begin{subfigure}[b]{0.24\linewidth}
		\centering
		\includegraphics[width=\linewidth]{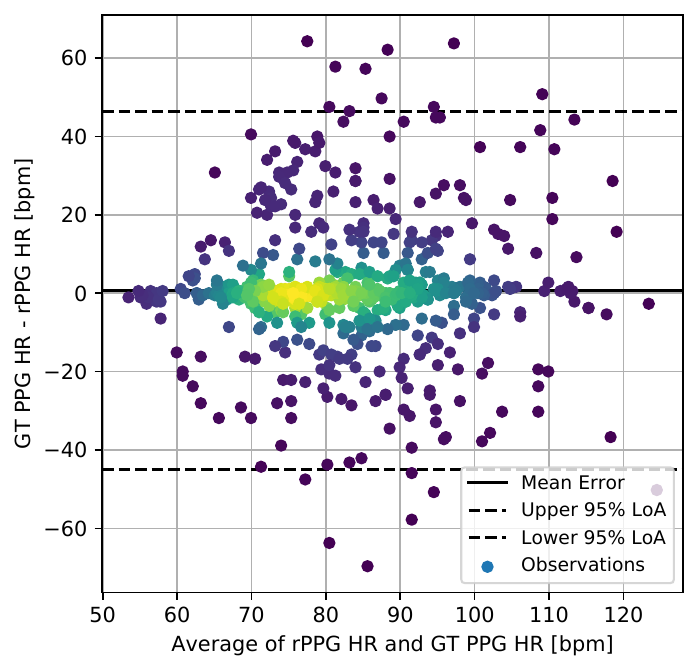}
		\caption{}
		\label{fig:cross_ba_ubfc2mmpd}
	\end{subfigure}
	\hfill
	\begin{subfigure}[b]{0.24\linewidth}
		\centering
		\includegraphics[width=\linewidth]{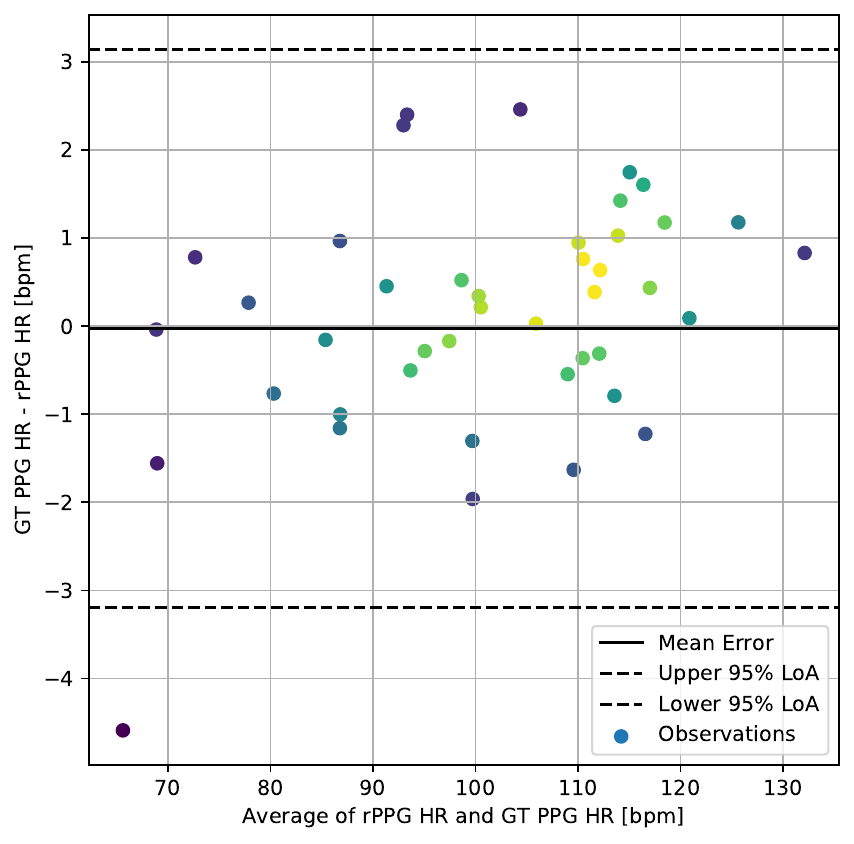}
		\caption{}
		\label{fig:cross_ba_pure2ubfc}
	\end{subfigure}
	\hfill
	\begin{subfigure}[b]{0.24\linewidth}
		\centering
		\includegraphics[width=\linewidth]{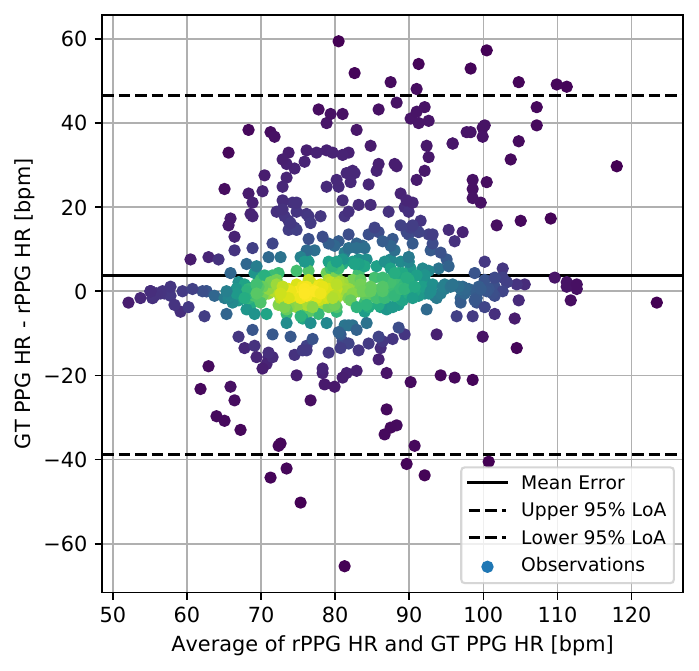}
		\caption{}
		\label{fig:cross_ba_pure2mmpd}
	\end{subfigure}
	
	\vspace{1mm}
	
	\begin{subfigure}[b]{0.24\linewidth}
		\centering
		\includegraphics[width=\linewidth]{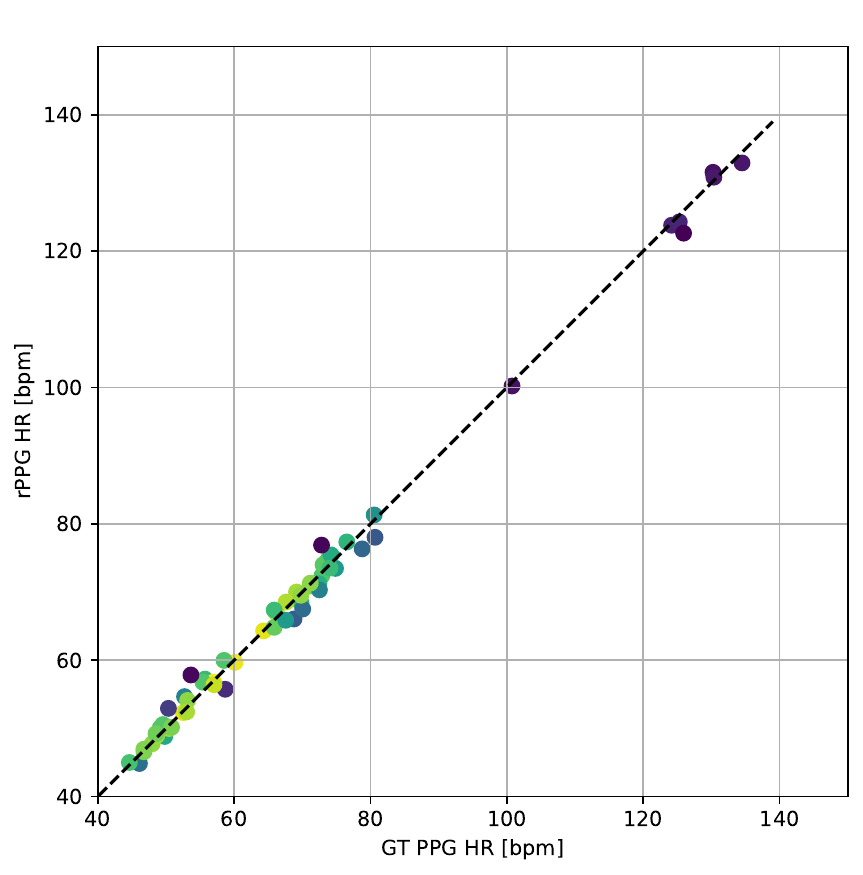}
		\caption{}
		\label{fig:cross_scatter_ubfc2pure}
	\end{subfigure}
	\hfill
	\begin{subfigure}[b]{0.24\linewidth}
		\centering
		\includegraphics[width=\linewidth]{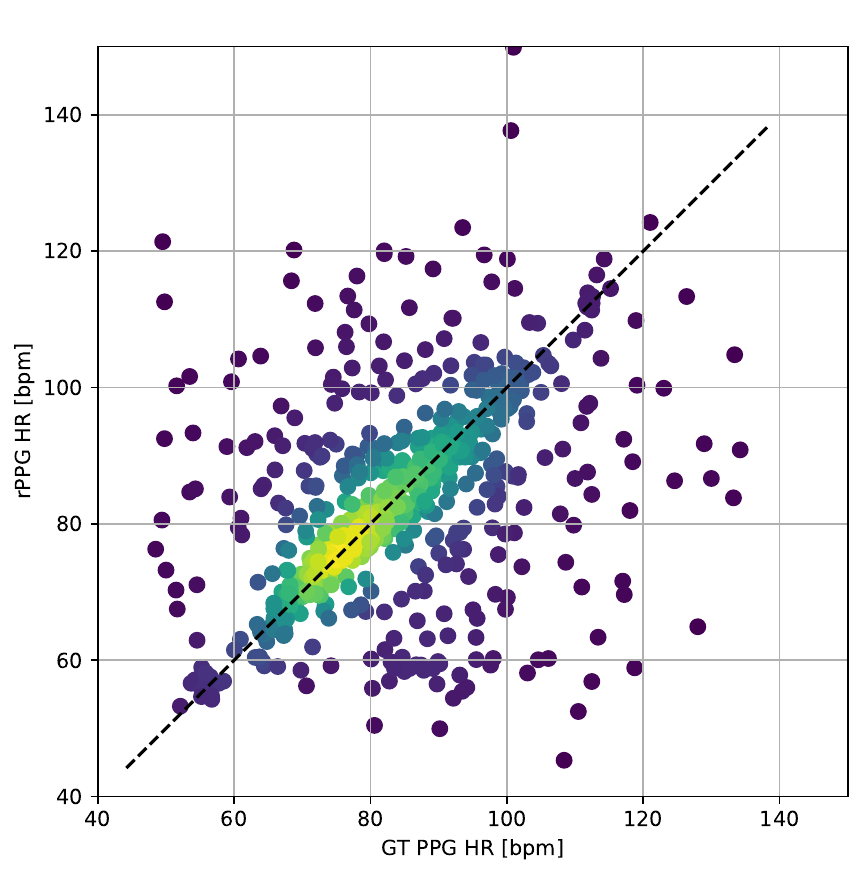}
		\caption{}
		\label{fig:cross_scatter_ubfc2mmpd}
	\end{subfigure}
	\hfill
	\begin{subfigure}[b]{0.24\linewidth}
		\centering
		\includegraphics[width=\linewidth]{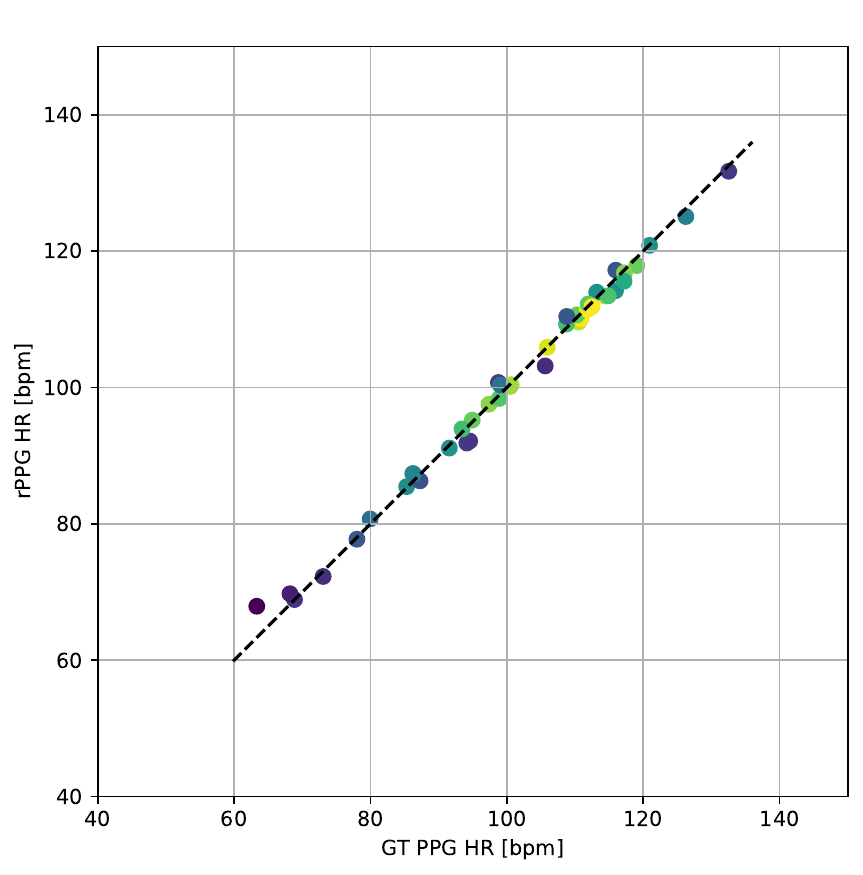}
		\caption{}
		\label{fig:cross_scatter_pure2ubfc}
	\end{subfigure}
	\hfill
	\begin{subfigure}[b]{0.24\linewidth}
		\centering
		\includegraphics[width=\linewidth]{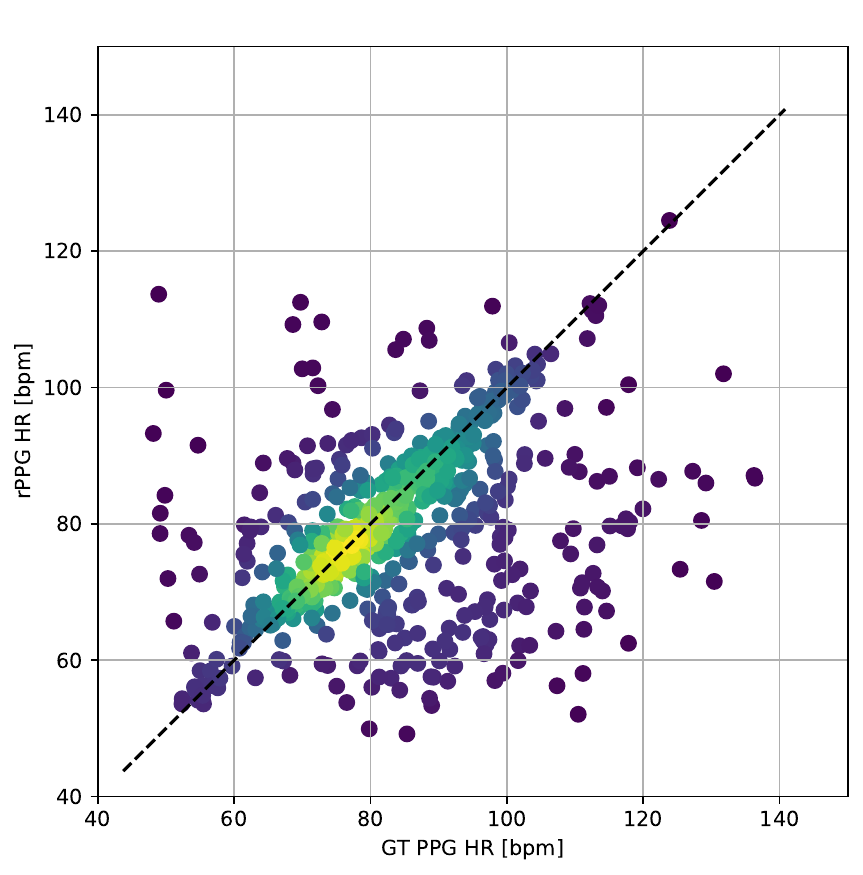}
		\caption{}
		\label{fig:cross_scatter_pure2mmpd}
	\end{subfigure}
	
	\caption{Cross-dataset evaluation results. Bland-Altman plots (a-d) and scatter plots (e-h) for models trained on UBFC and tested on PURE, trained on UBFC and tested on MMPD, trained on PURE and tested on UBFC, and trained on PURE and tested on MMPD.}
	\label{fig:cross_ba_scatter}
\end{figure}

Cross-dataset evaluation is a key indicator for assessing model generalization capability. Tables~\ref{tab:cross_ubfc_to_pure}, \ref{tab:cross_pure_to_ubfc}, and \ref{tab:cross_mmpd} present the cross-dataset testing results on PURE, UBFC-rPPG, and MMPD datasets. We adopt two training configurations and compare with both traditional signal processing methods and deep learning approaches.
Overall, our method achieves competitive performance and outperforms most compared methods across different train--test combinations.

When training on UBFC-rPPG and testing on PURE (Table~\ref{tab:cross_ubfc_to_pure}), our method achieves the best performance in MAE, RMSE, MAPE, and SNR, and ties for the best $\rho$. Compared with DualPhysMamba~\cite{dualphysmamba}, our method reduces the MAE, RMSE, and MAPE from 0.63 to 0.54~bpm, from 1.13 to 0.85~bpm, and from 0.93 to 0.81, corresponding to improvements of 14.3\%, 24.8\%, and 12.9\%, respectively.
When training on PURE and testing on UBFC-rPPG (Table~\ref{tab:cross_pure_to_ubfc}), our method achieves the best RMSE, MAPE, and SNR, while tying for the best MAE and $\rho$. In particular, it achieves an MAE of 0.77~bpm, an RMSE of 1.13~bpm, and a MAPE of 0.83, with the RMSE showing a 19.9\% improvement over the second-best result.
On the more challenging MMPD dataset (Table~\ref{tab:cross_mmpd}), our method maintains robust performance. 
When training on UBFC-rPPG and testing on MMPD, our method achieves the best overall performance among the compared methods.
Compared with RhythmMamba~\cite{Rhythmmamba}, our method reduces the MAE, RMSE, and MAPE by 8.8\%, 4.8\%, and 3.1\%, respectively, while improving the SNR from -8.28 to -7.37.


When training on PURE and testing on MMPD, GLP-Mamba achieves the best MAE of 9.56 bpm and MAPE of 11.06 among the compared methods, demonstrating its effectiveness in this challenging cross-dataset setting. Although DualPhysMamba achieves slightly better RMSE and correlation, GLP-Mamba remains competitive across the evaluated metrics.

To further evaluate the agreement between estimated and	reference heart rates, Fig.~\ref{fig:cross_ba_scatter}	presents the Bland--Altman (BA) and scatter plots
for cross-dataset scenarios. The BA plots show relatively narrow limits of agreement on UBFC-rPPG and PURE, while wider limits are observed on the more challenging MMPD dataset. Nevertheless, most observations remain within the limits of agreement, and the scatter plots show an overall alignment with the identity line $y=x$. These results suggest that GLP-Mamba maintains 	reasonable cross-dataset performance, although estimation variability is more pronounced on MMPD.

To further evaluate the cross-dataset generalization ability under a multi-source setting, we additionally conduct a dual-source training and single-target testing experiment, where PURE and UBFC-rPPG are jointly used for training and MMPD serves as the unseen target domain for testing only. As shown in Table~\ref{tab:multi_source_generalization}, our method achieves the lowest MAE and the highest correlation coefficient among all compared methods. Compared with PhysLLM~\cite{xie2026physllm} and PHASE-Net~\cite{zhao2026phase}, GLP-Mamba reduces the MAE from 9.95 and 9.76 to 9.62~bpm, corresponding to relative improvements of 3.3\% and 1.4\%, respectively. In addition, compared with PHASE-Net, our method improves the correlation coefficient from 0.39 to 0.42, indicating a stronger agreement between the estimated and ground-truth heart rates on the unseen MMPD dataset. Although PhysLLM obtains the lowest RMSE, our method achieves the best MAE and correlation performance, demonstrating its competitive performance under dual-source cross-dataset evaluation.

The results in both the intra-dataset and cross-dataset evaluations underscore the effectiveness of GLP-Mamba, and the additional dual-source evaluation further confirms its robustness under multi-source training. In particular, the competitive cross-dataset performance may be partly attributed to the DME, which enhances subtle pulse-related temporal dynamics while suppressing dataset-specific appearance interference. Furthermore, the TPM effectively captures both long-range physiological rhythms and short-term local variations, facilitating the learning of more robust and transferable rPPG representations.

\begin{table}[!t]
	\centering
	\caption{Dual-source cross-dataset evaluation by training on PURE and UBFC-rPPG and testing on MMPD.}
	\label{tab:multi_source_generalization}
	\renewcommand{\arraystretch}{0.70}
	\normalsize
	\begin{tabular}{lccc}
		\toprule
		Method & MAE$\downarrow$ & RMSE$\downarrow$ & $\rho\uparrow$ \\
		\midrule
		PhysNet~\cite{PhysNet}                & 11.00 & 17.30 & 0.28 \\
		PhysFormer~\cite{Physformer}          & 11.40 & 17.50 & 0.23 \\
		EfficientPhys~\cite{efficientphys}    & 11.80 & 18.90 & 0.22 \\
		RhythmFormer~\cite{zou2025rhythmformer} & 10.50 & 16.72 & 0.28 \\
		RhythmMamba~\cite{Rhythmmamba}        & 12.03 & 18.65 & 0.31 \\
		PhysLLM~\cite{xie2026physllm}         & 9.95  & \textbf{14.96} & -- \\
		PHASE-Net~\cite{zhao2026phase}        & \underline{9.76} & \underline{16.07} & \underline{0.39} \\
		Ours              & \textbf{9.62} & 16.25 & \textbf{0.42} \\
		\bottomrule
	\end{tabular}
\end{table}

\subsection{Computational Cost}
\label{sec:cost}
As shown in Table~\ref{tab:comp_cost}, we compare the number of 
parameters, multiply-accumulate operations (MACs), and inference time of end-to-end methods, 
along with their performance on the PURE dataset. 
For fair comparison, all runtime measurements were conducted using 
the same toolkit with a unified input size of $160\times128\times128$ 
($T\times H\times W$). 
Inference time was measured using CUDA Graphs with batch sizes of 1 and 8 in FP32 precision over 200 timed iterations after 50 warm-up iterations. The average inference time per clip is obtained by dividing the batch execution time by the batch size of 8.
Notably, our method achieves the lowest reported theoretical MAC count 
(7.37G MACs) among all compared deep learning approaches, representing 
a 43.0\% reduction in MACs compared with the state-of-the-art 
DualPhysMamba~\cite{dualphysmamba}, while simultaneously reducing 
the MAE from 0.18 to 0.15 on the PURE dataset. 
Although PhysMamba~\cite{physmamba} has fewer parameters, its estimation 
error is substantially higher than that of our method. 
Moreover, GLP-Mamba achieves the shortest average inference time (5.82 ms/clip) among the tested methods, representing a 26.2\% reduction compared with RhythmMamba, 
while maintaining competitive single-clip inference latency.
The profiled GLP-Mamba implementation also exhibits the lowest 
peak GPU memory allocated by PyTorch among the successfully 
evaluated methods, requiring 259.86 MiB and 1832.87 MiB 
at batch sizes of 1 and 8, respectively.
These results demonstrate that GLP-Mamba achieves a favorable trade-off 
between estimation accuracy, theoretical computational complexity, and practical inference efficiency.

\begin{table}[h]
	\centering
	\caption{Comparison of computational cost and performance. Params, MACs, LT$_1$, and Time denote parameter count (M), multiply-accumulate operations (G), inference latency (ms) at batch size 1, and average inference time per clip (ms/clip) at batch size 8, respectively.}
	\label{tab:comp_cost}
	\setlength{\tabcolsep}{4pt}
	\renewcommand{\arraystretch}{0.70}
	\normalsize
	\begin{tabular}{lccccccc}
		\toprule
		Method & Params$\downarrow$ 
		& MACs$\downarrow$ 
		& LT$_1\downarrow$
		& Time$\downarrow$
		& MAE$\downarrow$ & RMSE$\downarrow$ & $\rho\uparrow$ \\
		\midrule
		DeepPhys~\cite{DeepPhys} 
		& 7.50 & 120.00 
		& 25.29 & 25.82
		& 0.83 & 1.54 & 0.99 \\
		PhysNet~\cite{PhysNet} 
		& 0.70 & 70.12 
		& 27.00 & 22.41
		& 2.10 & 2.60 & 0.99 \\
		TS-CAN~\cite{TS-CAN} 
		& 7.50 & 120.00 
		& 27.49 & OOM
		& 2.48 & 9.01 & 0.92 \\
		PhysFormer~\cite{Physformer} 
		& 7.38 & 50.60 
		& 44.82 & 16.84
		& 1.10 & 1.75 & 0.99 \\
		EfficientPhys~\cite{efficientphys} 
		& 7.44 & 60.69 
		& 16.18 & 16.14
		& 1.33 & 5.99 & 0.97 \\
		PhysMamba~\cite{physmamba} 
		& \textbf{0.56} & 47.30 
		& 39.96 & 27.24
		& 1.10 & 1.75 & 0.99 \\
		RhythmMamba~\cite{Rhythmmamba} 
		& 2.00 & 13.24 
		& \textbf{10.36} & 7.89
		& 0.23 & 0.34 & 0.99 \\
		MaKAN-Mixer~\cite{MaKAN-Mixer} 
		& 3.80 & 12.25 
		& -- & --
		& 0.25 & 0.40 & 0.99 \\
		DualPhysMamba~\cite{dualphysmamba} 
		& 1.15 & 12.94 
		& -- & --
		& 0.18 & 0.31 & 0.99 \\
		Ours 
		& 1.84 & \textbf{7.37} 
		& 10.44 & \textbf{5.82}
		& \textbf{0.15} & \textbf{0.29} & \textbf{0.99} \\
		\bottomrule
	\end{tabular}
\end{table}

\subsection{Ablation Study}
\label{sec:ablation}

We conduct detailed ablation studies on the MMPD dataset to investigate the contributions of each component in the DME and TPM and to analyze how they affect the overall performance.


\noindent\textbf{Impact of Differential Motion Encoder.}
Table~\ref{tab:fusion_ablation_checkmark} presents the ablation results 
for DME components. Compared with the RGB-only baseline, using the 
Short-Diff branch reduces the MAE by 54.8\% and the RMSE by 27.8\%, 
while improving the correlation coefficient $\rho$ by 52.3\%. 
The Long-Diff branch achieves even larger gains, reducing the MAE 
by 59.1\% and the RMSE by 36.4\%, while improving $\rho$ by 59.1\%. 
These results indicate that temporal variation is much more informative 
than raw appearance information for pulse extraction on the challenging 
MMPD dataset. The stronger performance of the Long-Diff branch further 
suggests that a larger temporal interval is more effective for enhancing 
subtle physiological variations. The best performance is achieved when 
all three branches are used together, demonstrating that spatial 
appearance, short-term temporal changes, and long-term temporal 
differences provide complementary information for robust rPPG estimation. 
In addition, adaptive fusion brings a further gain on top of this 
three-branch design.
This finding is consistent with the analysis in Section~\ref{sec:cross}, which shows that the DME improves cross-dataset performance by enhancing temporal pulse cues and reducing appearance interference.

\begin{table}[h]
	\centering
	\caption{Ablation study of DME components on the MMPD dataset. Short denotes Short-Diff, Long denotes Long-Diff, and Fusion denotes Adaptive Fusion.}
	\label{tab:fusion_ablation_checkmark}
	\setlength{\tabcolsep}{5pt}
	\renewcommand{\arraystretch}{0.70}
	\normalsize
	\begin{tabular}{ccccccc}
		\toprule
		RGB & Short & Long & Fusion &
		MAE$\downarrow$ & RMSE$\downarrow$ & $\rho\uparrow$ \\
		\midrule
		\cmark & \xmark & \xmark & \xmark & 11.70 & 15.48 & 0.44 \\
		\xmark & \cmark & \xmark & \xmark & 5.29 & 11.17 & 0.67 \\
		\xmark & \xmark & \cmark & \xmark & 4.79 & 9.84 & 0.70 \\
		\cmark & \cmark & \xmark & \cmark & 3.68 & 8.02 & 0.80 \\
		\cmark & \xmark & \cmark & \cmark & 3.49 & 7.51 & 0.83 \\
		\cmark & \cmark & \cmark & \xmark & 3.32 & 7.08 & 0.85 \\
		\midrule
		\cmark & \cmark & \cmark & \cmark & \textbf{3.08} & \textbf{6.50} & \textbf{0.88} \\
		\bottomrule
	\end{tabular}
\end{table}

\noindent\textbf{Impact of Temporal Offsets.}

To further analyze the influence of temporal offsets in DME, we evaluate different combinations of Short-Diff and Long-Diff branches on the MMPD dataset. As shown in Table~\ref{tab:multi_temporal_scale_ablation}, the combination of Short=1 and Long=3 achieves the best performance. When the Short offset is increased, the Short-Diff branch deviates from instantaneous pulse fluctuations, reducing its sensitivity to fine-grained physiological cues. Using overly large offsets (e.g., Short=5 and Long=7) leads to notable performance degradation, as large temporal intervals introduce irregular motion variations and weaken the spatiotemporal representations learned by DME. These results validate that the combination of Short = 1 and Long = 3 provides an effective balance between capturing pulse-related temporal variations and suppressing motion artifacts.

\begin{table}[h]
	\centering
	\caption{Ablation study of temporal offset combinations in the DME on the MMPD dataset. Short and Long denote the temporal offsets used in the Short-Diff and Long-Diff branches, respectively.}
	\label{tab:multi_temporal_scale_ablation}
	\setlength{\tabcolsep}{7pt}
	\renewcommand{\arraystretch}{0.70}
	\normalsize
	\begin{tabular}{ccccc}
		\toprule
		Short & Long & MAE$\downarrow$ & RMSE$\downarrow$ & $\rho\uparrow$ \\
		\midrule
		1 & 2 & 3.78 & 8.03 & 0.80 \\
		1 & 3 (Ours) & \textbf{3.08} & \textbf{6.50} & \textbf{0.88} \\
		1 & 5 & 3.61 & 7.81 & 0.81 \\
		1 & 7 & 3.67 & 7.65 & 0.82 \\
		2 & 3 & 3.55 & 7.88 & 0.82 \\
		2 & 5 & 3.40 & 7.45 & 0.83 \\
		2 & 7 & 3.49 & 7.54 & 0.82 \\
		3 & 5 & 3.68 & 7.81 & 0.82 \\
		3 & 7 & 3.53 & 7.49 & 0.82 \\
		5 & 7 & 4.24 & 8.92 & 0.75 \\
		\bottomrule
	\end{tabular}
\end{table}


\noindent\textbf{Impact of Twin-Path Mamba.} Table~\ref{tab:tpm_ablation_mmpd} shows the ablation results for TPM components. The global path achieves lower estimation errors than the local path, indicating that modeling long-range periodic dependencies is more critical than relying solely on short-term local dynamics on the challenging MMPD dataset. Combining both paths further improves performance, suggesting that local temporal variations provide complementary fine-grained cues to the global rhythmic representation. Notably, compared with the version without DAG, introducing DAG reduces the MAE by 14.4\% and the RMSE by 16.8\%, while also improving the correlation coefficient $\rho$ to 0.88. 
This suggests that, under the large appearance and motion variations in MMPD, a fixed fusion strategy is insufficient, while DAG can dynamically adjust the contributions of global and local features to better accommodate distribution shifts.

\begin{figure}[t]
	\centering
	\renewcommand{\arraystretch}{0.8}
	\begin{subfigure}[b]{0.32\textwidth}
		\centering
		\includegraphics[width=\textwidth]{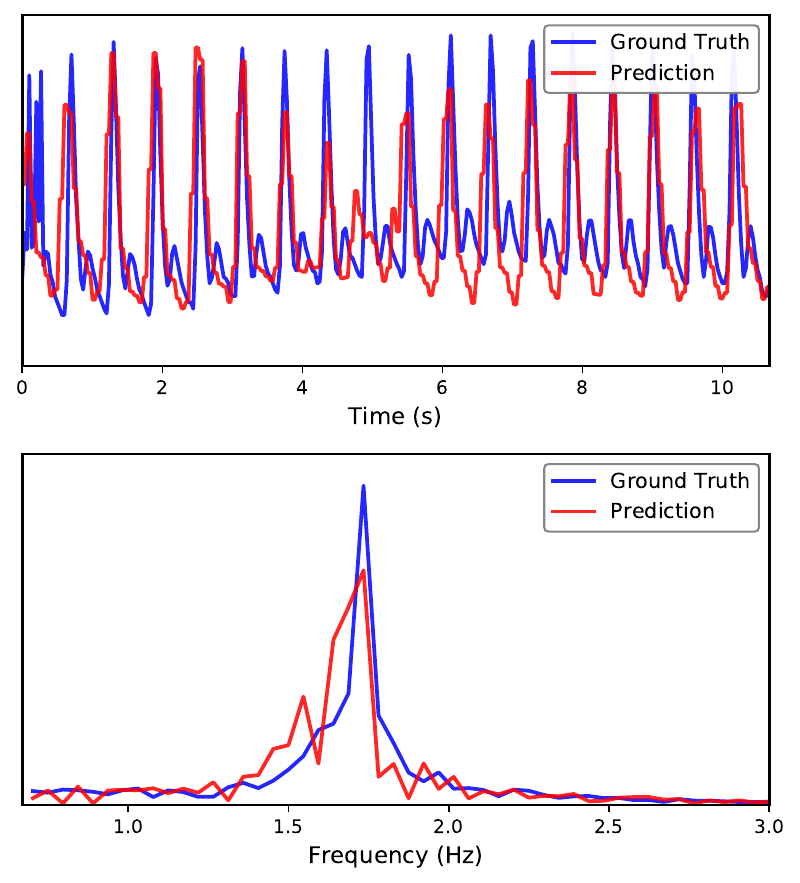}
		\caption{}
		\label{fig:ablation_local}
	\end{subfigure}
	\hfill
	\begin{subfigure}[b]{0.32\textwidth}
		\centering
		\includegraphics[width=\textwidth]{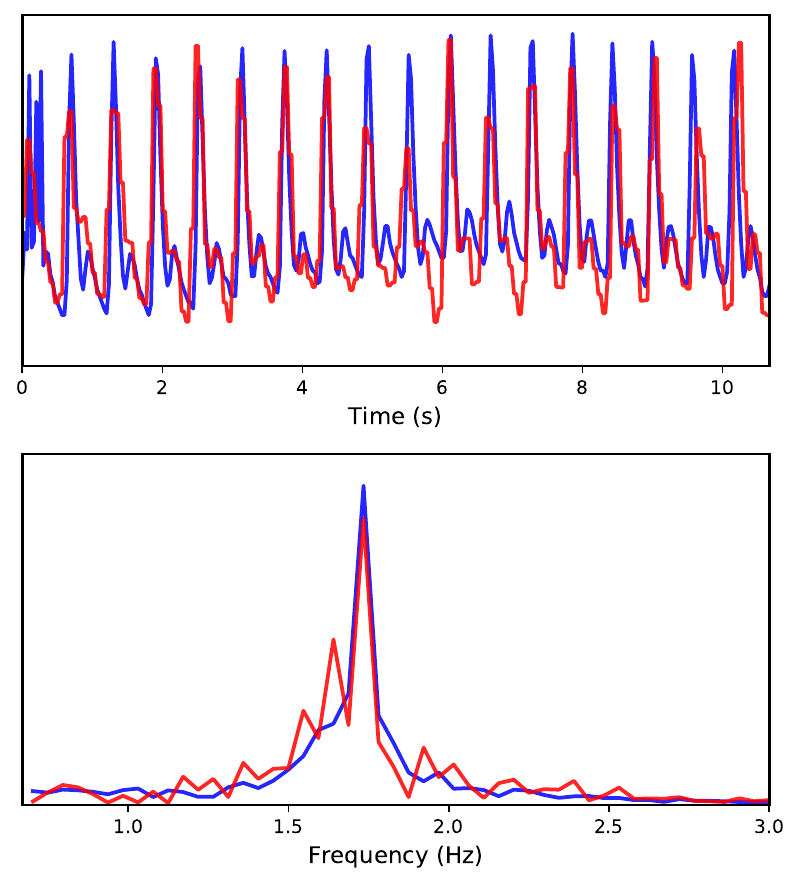}
		\caption{}
		\label{fig:ablation_global}
	\end{subfigure}
	\hfill
	\begin{subfigure}[b]{0.32\textwidth}
		\centering
		\includegraphics[width=\textwidth]{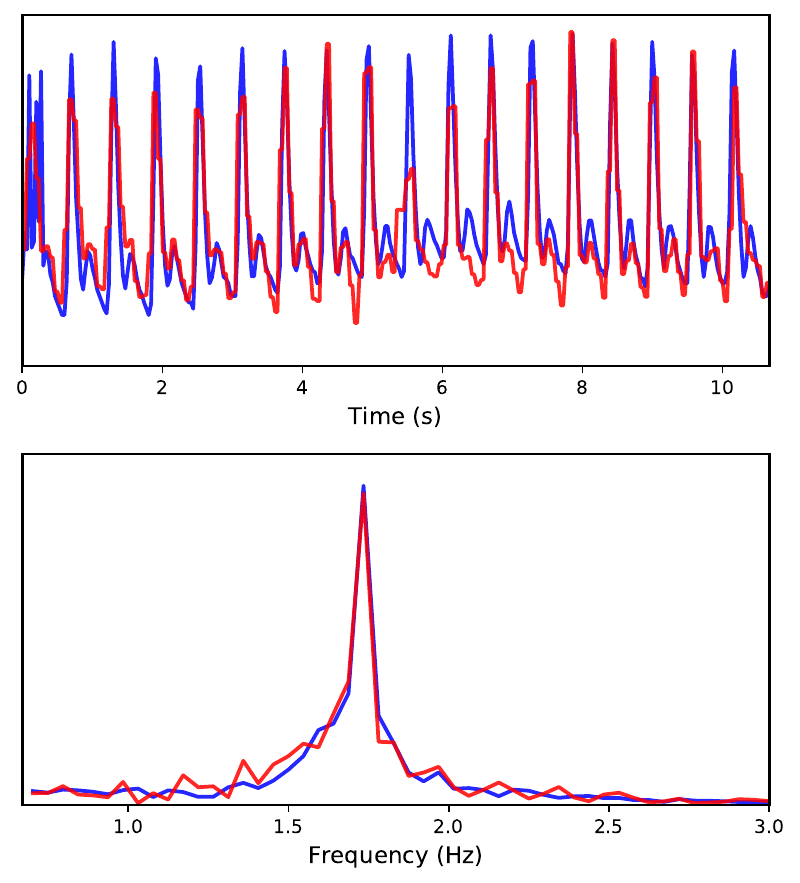}
		\caption{}
		\label{fig:ablation_full}
	\end{subfigure}
	\caption{Qualitative comparison of different path configurations on the same sample. (a) Local-only path. (b) Global-only path. (c) Full GLP-Mamba. Each subfigure shows time-domain signals (top) and frequency-domain spectra (bottom).}
	\label{fig:ablation_visualization}
\end{figure}

To further investigate how different path configurations contribute to temporal modeling, we visualize their modeling results on the same sample in Fig.~\ref{fig:ablation_visualization}. Both single-path variants capture the major signal trends but exhibit deviations in waveform details or spectral responses, whereas the full model better matches the ground truth in both the time and frequency domains.

Combining the quantitative results in Table~\ref{tab:tpm_ablation_mmpd} and the visualizations in Fig.~\ref{fig:ablation_visualization}, we further analyze the distinct roles of the global and local pathways. The Local-only variant, while sensitive to transient dynamics, lacks long-range constraints on physiological rhythms, leading to waveform distortions and spectral peak shifts. Conversely, the Global-only variant identifies the dominant heart rate frequency but struggles with fine-grained temporal alignment, resulting in phase lags or subtle waveform inconsistencies. These observations suggest that single-path modeling alone is insufficient to fully capture the dual-scale characteristics of rPPG signals, making it difficult to balance rhythmic stability and local precision. This finding is consistent with our design motivation that accurate rPPG estimation requires both long-range rhythm modeling and fine-grained local temporal perception.

\noindent\textbf{Impact of the Temporal Modeling Backbone.}

To verify the effectiveness of Mamba for temporal physiological modeling, 
we replace the temporal modeling backbone with TCN~\cite{bai2018empirical} 
and Transformer while keeping the other components and parameter settings 
unchanged. All backbone variants are evaluated using identical 
	input dimensions and consistent protocols for MAC counting and 
	inference time measurement. 
	
As shown in Table~\ref{tab:tpm_ablation_mmpd}, Mamba achieves the best 
numerical results in terms of MAE, RMSE, and $\rho$.
A paired Wilcoxon signed-rank test showed no statistically significant difference in overall estimation accuracy between Mamba and TCN ($p = 0.1646$).
Given the relatively small performance difference between Mamba and TCN 
in the complete framework, we further conduct a TCN Global-only ablation. 
This experiment yields an MAE of 4.45 bpm, an RMSE of 9.28 bpm, and a 
$\rho$ of 0.74.
Under the same Global-only setting, Mamba achieves numerically better results across all three metrics, suggesting its potential advantage in global temporal modeling. In addition, Mamba requires the fewest parameters and achieves the lowest reported theoretical MAC count among the three backbone variants. Considering the favorable trade-off between estimation accuracy and computational efficiency, we select Mamba as the temporal modeling backbone in GLP-Mamba.

\begin{table}[H]
	\centering
	\caption{Ablation study of TPM components and temporal modeling 
		backbones on the MMPD dataset. 
		Time denotes the average inference time 
		per clip (ms/clip) at a batch size of 8.}
	\label{tab:tpm_ablation_mmpd}
	\setlength{\tabcolsep}{3pt}
	\renewcommand{\arraystretch}{0.85}
	\small
	\begin{tabular}{lccccccccc}
		\toprule
		Global Backbone & Global & Local & DAG &
		MAE$\downarrow$ & RMSE$\downarrow$ & $\rho\uparrow$ &
		Params$\downarrow$ &
		MACs$\downarrow$ &
		Time$\downarrow$ \\
		\midrule
		Mamba & \cmark & \xmark & \xmark &
		3.84 & 8.68 & 0.76 & -- & -- & -- \\
		-- & \xmark & \cmark & \xmark &
		5.06 & 10.98 & 0.64 & -- & -- & -- \\
		Mamba & \cmark & \cmark & \xmark &
		3.60 & 7.81 & 0.81 & -- & -- & -- \\
		\midrule
		Transformer & \cmark & \cmark & \cmark &
		4.16 & 9.21 & 0.73 & 4.25 & 7.43 &
		\textbf{5.47} \\
		TCN & \cmark & \cmark & \cmark &
		3.15 & 6.54 & 0.86 & 4.22 & 7.57 &
		5.52 \\
		Mamba & \cmark & \cmark & \cmark &
		\textbf{3.08} & \textbf{6.50} & \textbf{0.88} &
		\textbf{1.84} & \textbf{7.37} &
		5.82 \\
		\bottomrule
	\end{tabular}
\end{table}

\noindent\textbf{Impact of Network Depth.}
To examine the influence of network depth and justify the default setting of GLP-Mamba, we vary the number of GLP-Mamba blocks $N$ while keeping other settings unchanged. In our main model, $N$ is set to 24. As shown in Table~\ref{tab:depth_ablation}, the performance improves as the network depth increases from $N=6$ to $N=24$, where the full GLP-Mamba achieves the best MAE, RMSE, and $\rho$ values of 3.08, 6.50, and 0.88, respectively. This suggests that increasing the depth helps the model capture richer temporal physiological dependencies. However, when the depth is further increased to $N=30$, the performance deteriorates noticeably, indicating that an overly deep architecture may introduce optimization difficulty or redundant temporal representations. Therefore, we adopt $N=24$ as the default depth of GLP-Mamba in all main experiments.

\begin{table}[!t]
	\centering
	\caption{Ablation study on network depth (number of GLP-Mamba blocks $N$).}  
	\label{tab:depth_ablation}   
	\renewcommand{\arraystretch}{0.70}   
	\normalsize     
	\begin{tabular}{lccc}
		\toprule
		Depth & MAE$\downarrow$ & RMSE$\downarrow$ & $\rho\uparrow$ \\
		\midrule
		$N=6$  & 3.40 & 7.35 & 0.83 \\
		$N=12$ & 3.10 & 7.04 & 0.84 \\
		$N=18$ & 3.10 & 6.87 & 0.85 \\
		$N=24$ (Ours) & \textbf{3.08} & \textbf{6.50} & \textbf{0.88} \\
		$N=30$ & 4.42 & 9.43 & 0.73 \\
		\bottomrule
	\end{tabular}
\end{table}

\noindent\textbf{Inference-Batch Robustness of DAG.}
On MMPD, we evaluate the pretrained model without retraining. Batch sizes of 1, 2, 4, and 8 yield MAEs of 3.0552, 3.0822, 3.0899, and 3.0822 bpm, respectively, with a maximum variation of 0.0347 bpm.	For 24 clips from seven test participants, we vary accompanying samples five times at batch sizes of 2, 4, and 8, resulting in 360 comparisons. Heart-rate estimates remain unchanged in 85.6\%	of comparisons, with a mean absolute difference	of 0.239 bpm, indicating limited overall sensitivity	but some sample-level variation.

Overall, these ablation studies validate the effectiveness of the main designs in GLP-Mamba. The DME-related results show that multi-scale temporal differences and adaptive fusion enhance pulse-related cues beyond RGB appearance alone. The TPM ablation shows the complementarity of global and local pathways, while DAG improves feature fusion under challenging motion and appearance variations. The backbone and depth analyses further support the choice of Mamba and the default depth of $N=24$, considering estimation performance and model complexity.

\subsection{Comparison Under Challenging Scenarios}
\label{sec:challenging_scenarios}

	To complement the overall comparison, we conduct a subgroup analysis on representative challenging conditions from the subject-disjoint MMPD test set using the same FFT-based protocol as the main experiments. As shown in Table~\ref{tab:mmpd_subgroup}, GLP-Mamba performs favorably under severe motion interference, reducing the walking MAE from 11.51~bpm to 7.72~bpm and improving the correlation from 0.17 to 0.54. It also achieves lower MAE and higher correlation under both LED illumination conditions and the available Type III and Type V skin-tone subgroups, although the Type V result should be interpreted cautiously due to the limited number of subjects.

\begin{figure*}[t]
	\centering
	\includegraphics[width=0.90\textwidth]{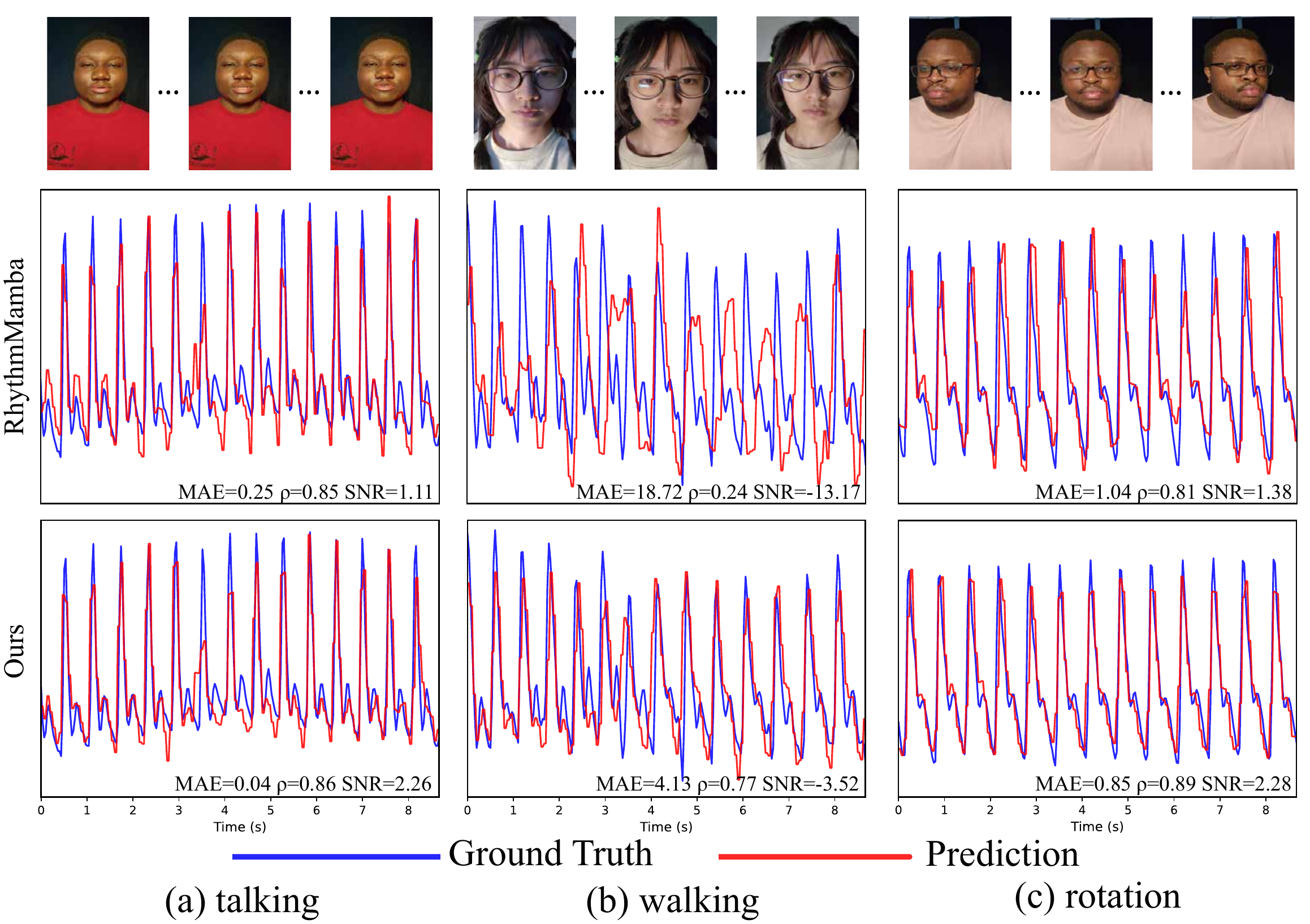}
	\caption{Representative waveform-level comparisons under challenging scenarios in the MMPD dataset. The blue and red curves denote the ground-truth and predicted rPPG signals, respectively. The quantitative metrics shown in each panel correspond to the displayed case.}
	\label{fig:comparison}
\end{figure*}

	We further provide qualitative comparisons on challenging MMPD samples in Fig.~\ref{fig:comparison}. In the displayed walking and head-rotation cases, GLP-Mamba produces predictions that more closely follow the ground-truth waveform than RhythmMamba~\cite{Rhythmmamba}, with better temporal consistency and fewer visible distortions.

\begin{table*}[t]
		\centering
		\caption{Comparison between RhythmMamba and GLP-Mamba under representative motion, illumination, and skin-tone conditions on the MMPD test set.}
		\label{tab:mmpd_subgroup}
		\setlength{\tabcolsep}{6pt}
		\renewcommand{\arraystretch}{0.70}
		\begin{tabular}{llc|cc|cc}
			\toprule
			\multirow{2}{*}{Attribute} & \multirow{2}{*}{Subgroup} & \multirow{2}{*}{Subjects} & \multicolumn{2}{c|}{RhythmMamba} & \multicolumn{2}{c}{GLP-Mamba} \\
			\cmidrule(lr){4-5}\cmidrule(lr){6-7}
			& & & MAE$\downarrow$ & $\rho\uparrow$ & MAE$\downarrow$ & $\rho\uparrow$ \\
			\midrule
			\multirow{3}{*}{Motion} & Rotation & 7 & 3.24 & 0.75 & \textbf{3.11} & \textbf{0.84} \\
			& Talking & 7 & \textbf{1.50} & 0.90 & 1.52 & \textbf{0.91} \\
			& Walking & 7 & 11.51 & 0.17 & \textbf{7.72} & \textbf{0.54} \\
			\midrule
			\multirow{2}{*}{Illumination} & LED-low & 7 & 3.95 & 0.84 & \textbf{2.67} & \textbf{0.92} \\
			& LED-high & 7 & 4.24 & 0.81 & \textbf{3.89} & \textbf{0.85} \\
			\midrule
			\multirow{2}{*}{Skin tone} & Type III & 4 & 2.69 & 0.86 & \textbf{2.23} & \textbf{0.89} \\
			& Type V & 2 & 6.41 & 0.66 & \textbf{4.83} & \textbf{0.86} \\
			\bottomrule
		\end{tabular}
		
\end{table*}

\section{Limitations}
\label{sec:limitations}

Although GLP-Mamba achieves promising performance on existing rPPG benchmarks, several aspects remain worthy of further investigation.
First, although the current evaluation covers three widely used public rPPG datasets, the diversity of real-world acquisition conditions remains limited. While MMPD includes variations in motion, illumination, skin tone, and subject appearance, more fine-grained subgroup analyses are still needed to better understand model behavior under different acquisition factors. Future work will further evaluate GLP-Mamba in more complex scenarios, such as low-light conditions, occlusions, and outdoor environments.
Second, DME adopts predefined temporal differences to enhance motion-related physiological cues. Although the temporal-offset ablation supports the adopted setting, fixed temporal differences may limit adaptability when video conditions or physiological rhythms vary. Future work will explore more adaptive temporal-difference mechanisms and further compare them with existing rPPG motion representations.
Finally, inference efficiency and memory consumption across different hardware platforms warrant further investigation.
\section{Conclusion}
In this paper, we propose GLP-Mamba to address the fundamental challenge of balancing long-term rhythm stability with short-term local sensitivity in rPPG estimation. The proposed architecture integrates a Differential Motion Encoder (DME) to enhance subtle pulse-related cues under complex spatiotemporal interference, and a Twin-Path Mamba (TPM) module that jointly models global physiological rhythms and local temporal variations. Extensive experiments on multiple public rPPG datasets demonstrate that GLP-Mamba achieves competitive performance, favorable cross-dataset generalization, and a favorable trade-off between estimation accuracy and theoretical computational cost.
Future work will focus on further investigating temporal modeling mechanisms and model compression for efficient deployment.

\section*{Data availability}
The data supporting the findings of this study are available from the authors upon reasonable request.

\section*{Declaration of interests}
The authors declare that they have no known competing financial interests or personal relationships that could have appeared to influence the work reported in this paper.

\section*{Declaration of generative AI and AI-assisted technologies in the manuscript preparation process}
We used generative AI tools, including ChatGPT, solely to improve the clarity and readability of this manuscript. We carefully reviewed and revised the generated text where necessary and take full responsibility for the final content of the manuscript.

\section*{Acknowledgments}
This work was supported by the Qingdao Science and Technology Benefiting the People Demonstration Program–2025 Urban Quality Improvement Project, China (Grant No. 25-1-5-cspz-21-nsh).

\appendix
\section{Multi-Seed Stability Analysis}
\label{app:multi_seed}

To assess training stability, GLP-Mamba was independently trained using five random seeds (100, 2024, 3407, 1001, and 1007) under identical settings, as summarized in Table~\ref{tab:multi_seed}. The standard deviations of MAE were 0.025, 0.037, and 0.037 on the PURE, UBFC-rPPG, and MMPD intra-dataset benchmarks, respectively, indicating limited sensitivity to random initialization. For PURE and UBFC-rPPG, the Pearson correlation coefficients remained consistently close to 1.0 across all runs and exhibited negligible variation at the reported precision; therefore, they were omitted from the table for conciseness.

%
%

\begin{table}[t] 
	\centering 
	\caption{Multi-seed stability of GLP-Mamba over five independent runs. SD denotes the standard deviation across the five runs.} 
	\label{tab:multi_seed} 
	\normalsize 
	\renewcommand{\arraystretch}{0.70} 
	\setlength{\tabcolsep}{5pt} 
	
	\begin{tabular}{llcc} 
		\toprule 
		Dataset & Metric & Mean $\pm$ SD & 95\% CI \\ 
		\midrule 
		\multirow{2}{*}{PURE} 
		& MAE$\downarrow$ & $0.148 \pm 0.025$ & $[0.117,\,0.179]$ \\ 
		& RMSE$\downarrow$ & $0.284 \pm 0.026$ & $[0.252,\,0.316]$ \\ 
		\midrule 
		\multirow{2}{*}{UBFC-rPPG} 
		& MAE$\downarrow$ & $0.484 \pm 0.037$ & $[0.438,\,0.530]$ \\ 
		& RMSE$\downarrow$ & $0.656 \pm 0.059$ & $[0.583,\,0.729]$ \\ 
		\midrule 
		\multirow{3}{*}{MMPD} 
		& MAE$\downarrow$ & $3.068 \pm 0.037$ & $[3.022,\,3.114]$ \\ 
		& RMSE$\downarrow$ & $6.496 \pm 0.055$ & $[6.428,\,6.564]$ \\ 
		& $\rho\uparrow$ & $0.878 \pm 0.004$ & $[0.872,\,0.884]$ \\ 
		\bottomrule 
	\end{tabular} 
\end{table}


  \bibliographystyle{elsarticle-num}
  \bibliography{reference}

@article{shi2019atrial,
	title={Atrial fibrillation detection from face videos by fusing subtle variations},
	author={Shi, Jingang and Alikhani, Iman and Li, Xiaobai and Yu, Zitong and Sepp{\"a}nen, Tapio and Zhao, Guoying},
	journal={IEEE Transactions on Circuits and Systems for Video Technology},
	volume={30},
	number={8},
	pages={2781--2795},
	year={2019},
	publisher={IEEE}
}

@article{huang2023challenges,
	title={Challenges and prospects of visual contactless physiological monitoring in clinical study},
	author={Huang, Bin and Hu, Shen and Liu, Zimeng and Lin, Chun-Liang and Su, Junfeng and Zhao, Changchen and Wang, Li and Wang, Wenjin},
	journal={NPJ Digital Medicine},
	volume={6},
	number={1},
	pages={231},
	year={2023},
	publisher={Nature Publishing Group UK London}
}

@article{POS,
	title={Algorithmic principles of remote PPG},
	author={Wang, Wenjin and Den Brinker, Albertus C and Stuijk, Sander and De Haan, Gerard},
	journal={IEEE Transactions on Biomedical Engineering},
	volume={64},
	number={7},
	pages={1479--1491},
	year={2016},
	publisher={IEEE}
}

@article{ICA,
	title={Non-contact, automated cardiac pulse measurements using video imaging and blind source separation.},
	author={Poh, Ming-Zher and McDuff, Daniel J and Picard, Rosalind W},
	journal={Optics express},
	volume={18},
	number={10},
	pages={10762--10774},
	year={2010},
	publisher={Optical Society of America}
}

@article{CHROM,
	title={Robust pulse rate from chrominance-based rPPG},
	author={De Haan, Gerard and Jeanne, Vincent},
	journal={IEEE transactions on biomedical engineering},
	volume={60},
	number={10},
	pages={2878--2886},
	year={2013},
	publisher={IEEE}
}

@inproceedings{DeepPhys,
	title={Deepphys: Video-based physiological measurement using convolutional attention networks},
	author={Chen, Weixuan and McDuff, Daniel},
	booktitle={Proceedings of the european conference on computer vision (ECCV)},
	pages={349--365},
	year={2018}
}

@inproceedings{PhysNet,
	title     = {Remote Photoplethysmograph Signal Measurement from Facial Videos Using Spatio-Temporal Networks},
	author    = {Yu, Zitong and Li, Xiaobai and Zhao, Guoying},
	booktitle = {Proceedings of the British Machine Vision Conference (BMVC)},
	year      = {2019},
	note      = {BMVC 2019, Cardiff, UK, Sep 9--12, 2019. Paper 277}
}

@article{TS-CAN,
	title={Multi-task temporal shift attention networks for on-device contactless vitals measurement},
	author={Liu, Xin and Fromm, Josh and Patel, Shwetak and McDuff, Daniel},
	journal={Advances in Neural Information Processing Systems},
	volume={33},
	pages={19400--19411},
	year={2020}
}

@inproceedings{Physformer,
	title={Physformer: Facial video-based physiological measurement with temporal difference transformer},
	author={Yu, Zitong and Shen, Yuming and Shi, Jingang and Zhao, Hengshuang and Torr, Philip HS and Zhao, Guoying},
	booktitle={Proceedings of the IEEE/CVF conference on computer vision and pattern recognition},
	pages={4186--4196},
	year={2022}
}

@inproceedings{mamba,
	title={Mamba: Linear-time sequence modeling with selective state spaces},
	author={Gu, Albert and Dao, Tri},
	booktitle={First conference on language modeling},
	year={2024}
}

@article{MaKAN-Mixer,
	title={MaKAN-Mixer: Channel Interaction-Based Mamba Method for rPPG Extraction},
	author={Zhang, Hengrui and Liao, Feiyang and Yuan, Gang and Jin, Haoyang and Xie, Biao and Cao, Xu and Fu, Mingcui and Zheng, Jian},
	journal={IEEE Journal of Biomedical and Health Informatics},
	year={2025},
	publisher={IEEE}
}

@article{dualphysmamba,
	title={DualPhysMamba: Efficient end-to-end network based on noise modeling for remote photoplethysmography measurement},
	author={Li, Jixiang and Peng, Jianxin},
	journal={Applied Soft Computing},
	pages={114328},
	year={2025},
	publisher={Elsevier}
}

@inproceedings{Lstc-rppg,
	title={Lstc-rppg: Long short-term convolutional network for remote photoplethysmography},
	author={Lee, Jun Seong and Hwang, Gyutae and Ryu, Moonwook and Lee, Sang Jun},
	booktitle={Proceedings of the IEEE/CVF Conference on Computer Vision and Pattern Recognition},
	pages={6015--6023},
	year={2023}
}

@inproceedings{Rhythmmamba,
	title={RhythmMamba: Fast, Lightweight, and Accurate Remote Physiological Measurement},
	author={Zou, Bochao and Guo, Zizheng and Hu, Xiaocheng and Ma, Huimin},
	booktitle={Proceedings of the AAAI Conference on Artificial Intelligence},
	volume={39},
	number={10},
	pages={11077--11085},
	year={2025}
}

@inproceedings{PCA,
	title={Measuring pulse rate with a webcam—a non-contact method for evaluating cardiac activity},
	author={Lewandowska, Magdalena and Rumi{\'n}ski, Jacek and Kocejko, Tomasz and Nowak, J{\k{e}}drzej},
	booktitle={2011 federated conference on computer science and information systems (FedCSIS)},
	pages={405--410},
	year={2011},
	organization={IEEE}
}

@inproceedings{efficientphys,
	title={Efficientphys: Enabling simple, fast and accurate camera-based cardiac measurement},
	author={Liu, Xin and Hill, Brian and Jiang, Ziheng and Patel, Shwetak and McDuff, Daniel},
	booktitle={Proceedings of the IEEE/CVF winter conference on applications of computer vision},
	pages={5008--5017},
	year={2023}
}

@article{physformer++,
	title={Physformer++: Facial video-based physiological measurement with slowfast temporal difference transformer},
	author={Yu, Zitong and Shen, Yuming and Shi, Jingang and Zhao, Hengshuang and Cui, Yawen and Zhang, Jiehua and Torr, Philip and Zhao, Guoying},
	journal={International Journal of Computer Vision},
	volume={131},
	number={6},
	pages={1307--1330},
	year={2023},
	publisher={Springer}
}

@inproceedings{PURE,
	title={Non-contact video-based pulse rate measurement on a mobile service robot},
	author={Stricker, Ronny and M{\"u}ller, Steffen and Gross, Horst-Michael},
	booktitle={The 23rd IEEE International Symposium on Robot and Human Interactive Communication},
	pages={1056--1062},
	year={2014},
	organization={IEEE}
}

@article{UBFC,
	title={Unsupervised skin tissue segmentation for remote photoplethysmography},
	author={Bobbia, Serge and Macwan, Richard and Benezeth, Yannick and Mansouri, Alamin and Dubois, Julien},
	journal={Pattern recognition letters},
	volume={124},
	pages={82--90},
	year={2019},
	publisher={Elsevier}
}

@inproceedings{MMPD,
	title={Mmpd: Multi-domain mobile video physiology dataset},
	author={Tang, Jiankai and Chen, Kequan and Wang, Yuntao and Shi, Yuanchun and Patel, Shwetak and McDuff, Daniel and Liu, Xin},
	booktitle={2023 45th Annual International Conference of the IEEE Engineering in Medicine \& Biology Society (EMBC)},
	pages={1--5},
	year={2023},
	organization={IEEE}
}

@article{toolbox,
	title={rppg-toolbox: Deep remote ppg toolbox},
	author={Liu, Xin and Narayanswamy, Girish and Paruchuri, Akshay and Zhang, Xiaoyu and Tang, Jiankai and Zhang, Yuzhe and Sengupta, Roni and Patel, Shwetak and Wang, Yuntao and McDuff, Daniel},
	journal={Advances in Neural Information Processing Systems},
	volume={36},
	pages={68485--68510},
	year={2023}
}

@inproceedings{vspetlik2018visual,
	title={Visual heart rate estimation with convolutional neural network},
	author={{\v{S}}petl{\'\i}k, Radim and Franc, Vojtech and Matas, Jir{\'\i}},
	booktitle={Proceedings of the british machine vision conference, Newcastle, UK},
	pages={3--6},
	year={2018}
}

@inproceedings{lu2021dual,
	title={Dual-gan: Joint bvp and noise modeling for remote physiological measurement},
	author={Lu, Hao and Han, Hu and Zhou, S Kevin},
	booktitle={Proceedings of the IEEE/CVF conference on computer vision and pattern recognition},
	pages={12404--12413},
	year={2021}
}

@article{song2021pulsegan,
	title={PulseGAN: Learning to generate realistic pulse waveforms in remote photoplethysmography},
	author={Song, Rencheng and Chen, Huan and Cheng, Juan and Li, Chang and Liu, Yu and Chen, Xun},
	journal={IEEE Journal of Biomedical and Health Informatics},
	volume={25},
	number={5},
	pages={1373--1384},
	year={2021},
	publisher={IEEE}
}

@inproceedings{Synrhythm,
	title={Synrhythm: Learning a deep heart rate estimator from general to specific},
	author={Niu, Xuesong and Han, Hu and Shan, Shiguang and Chen, Xilin},
	booktitle={2018 24th international conference on pattern recognition (ICPR)},
	pages={3580--3585},
	year={2018},
	organization={IEEE}
}

@inproceedings{meta-rPPG,
	title={Meta-rppg: Remote heart rate estimation using a transductive meta-learner},
	author={Lee, Eugene and Chen, Evan and Lee, Chen-Yi},
	booktitle={European conference on computer vision},
	pages={392--409},
	year={2020},
	organization={Springer}
}

@inproceedings{physmamba,
	title={PhysMamba: Efficient remote physiological measurement with SlowFast temporal difference mamba},
	author={Luo, Chaoqi and Xie, Yiping and Yu, Zitong},
	booktitle={Chinese Conference on Biometric Recognition},
	pages={248--259},
	year={2024},
	organization={Springer}
}

@inproceedings{SINC,
	title={Non-contrastive unsupervised learning of physiological signals from video},
	author={Speth, Jeremy and Vance, Nathan and Flynn, Patrick and Czajka, Adam},
	booktitle={Proceedings of the IEEE/CVF Conference on Computer Vision and Pattern Recognition},
	pages={14464--14474},
	year={2023}
}

@inproceedings{TFA-PFE,
	title={Learning motion-robust remote photoplethysmography through arbitrary resolution videos},
	author={Li, Jianwei and Yu, Zitong and Shi, Jingang},
	booktitle={Proceedings of the AAAI conference on artificial intelligence},
	volume={37},
	number={1},
	pages={1334--1342},
	year={2023}
}

@inproceedings{DeeprPPG,
	title={A general remote photoplethysmography estimator with spatiotemporal convolutional network},
	author={Liu, Si-Qi and Yuen, Pong C},
	booktitle={2020 15th IEEE international conference on automatic face and gesture recognition (FG 2020)},
	pages={481--488},
	year={2020},
	organization={IEEE}
}

@article{Spiking-PhysFormer,
	title={Spiking-PhysFormer: Camera-based remote photoplethysmography with parallel spike-driven transformer},
	author={Liu, Mingxuan and Tang, Jiankai and Chen, Yongli and Li, Haoxiang and Qi, Jiahao and Li, Siwei and Wang, Kegang and Gan, Jie and Wang, Yuntao and Chen, Hong},
	journal={Neural Networks},
	volume={185},
	pages={107128},
	year={2025},
	publisher={Elsevier}
}

@inproceedings{LGI,
	title={Local group invariance for heart rate estimation from face videos in the wild},
	author={Pilz, Christian S and Zaunseder, Sebastian and Krajewski, Jarek and Blazek, Vladimir},
	booktitle={Proceedings of the IEEE conference on computer vision and pattern recognition workshops},
	pages={1254--1262},
	year={2018}
}

@article{ji2025global,
	title={Global and Local Mamba Network for Multi-Modality Medical Image Super-Resolution},
	author={Ji, Zexin and Zou, Beiji and Kui, Xiaoyan and Thureau, Sbastien and Ruan, Su},
	journal={Pattern Recognition},
	pages={112888},
	year={2025},
	publisher={Elsevier}
}

@article{truong2025sc,
	title={SC-MambaFew: Few-shot learning based on Mamba and selective spatial-channel attention for bearing fault diagnosis},
	author={Truong, Gia-Bao and Tran, Thi-Thao and Than, Nhu-Linh and Nguyen, Van Quang and Nguyen, Thi Hue and Pham, Van-Truong},
	journal={Computers and Electrical Engineering},
	volume={123},
	pages={110004},
	year={2025},
	publisher={Elsevier}
}

@article{KAN,
	title={Kan: Kolmogorov-arnold networks},
	author={Liu, Ziming and Wang, Yixuan and Vaidya, Sachin and Ruehle, Fabian and Halverson, James and Solja{\v{c}}i{\'c}, Marin and Hou, Thomas Y and Tegmark, Max},
	journal={arXiv preprint arXiv:2404.19756},
	year={2024}
}

@article{liang2025gl,
	title={GL-mamba-net: A magnetic resonance imaging restoration network with global-local mamba},
	author={Liang, Ke and Lin, Zhijin and Yang, Jie and Yu, Teng and Chi, Jieru and Liu, Feng},
	journal={Magnetic Resonance Imaging},
	pages={110574},
	year={2025},
	publisher={Elsevier}
}

@article{yu2020autohr,
	title={Autohr: A strong end-to-end baseline for remote heart rate measurement with neural searching},
	author={Yu, Zitong and Li, Xiaobai and Niu, Xuesong and Shi, Jingang and Zhao, Guoying},
	journal={IEEE Signal Processing Letters},
	volume={27},
	pages={1245--1249},
	year={2020},
	publisher={IEEE}
}

@article{zou2025rhythmformer,
	title = {RhythmFormer: Extracting patterned rPPG signals based on periodic sparse attention},
	journal = {Pattern Recognition},
	volume = {164},
	pages = {111511},
	year = {2025},
	issn = {0031-3203},
	author = {Bochao Zou and Zizheng Guo and Jiansheng Chen and Junbao Zhuo and Weiran Huang and Huimin Ma},
}

@article{li2025lst,
	title={Lst-rppg: A long-range spatio-temporal model for high-accuracy heart rate variability measurement},
	author={Li, Jiajie and Cheng, Juan and Song, Rencheng and Liu, Yu},
	journal={Expert Systems with Applications},
	pages={129526},
	year={2025},
	publisher={Elsevier}
}

@article{zhiyuan2025phys,
	title={Phys-vim: State space model for remote physiological measurement},
	author={Zhiyuan, Chang and Wang, Haoxiang and Han, Yuhao and Lv, Jianming and Li, Bilian},
	journal={Neurocomputing},
	pages={131405},
	year={2025},
	publisher={Elsevier}
}

@article{fan2025fsmamba,
	title={FSMamba: A Dual-Expert Architecture with Fast Global Attention and Local-Enhanced State-space Mamba for Time Series Forecasting},
	author={Fan, Shiming and Wang, Hua and Zhang, Fan},
	journal={Knowledge-Based Systems},
	pages={115233},
	year={2025},
	publisher={Elsevier}
}

@article{fu2025synergistic,
	title={Synergistic Mamba: Mastering Global Frequency and Local Spatial Contexts for Low-light image Enhancement},
	author={Fu, Shijun and Liu, Pingping and Zhang, Tongshun and Zhao, Hongwei and Zhou, Qiuzhan},
	journal={Expert Systems with Applications},
	pages={130946},
	year={2025},
	publisher={Elsevier}
}

@article{zhang2026noise,
	title={Noise-resilient spatial--channel refinement for robust remote photoplethysmography},
	author={Zhang, Xianwei and Qiao, Feng and Zang, Qiaochu and Chen, Zhe and Xie, Xiaoting and Zhao, Siwen and Lin, Sen and Li, Yujun},
	journal={Frontiers in Bioengineering and Biotechnology},
	volume={14},
	pages={1819324},
	year={2026},
	publisher={Frontiers Media SA}
}

@inproceedings{xie2026physllm,
	title={PhysLLM: Harnessing Large Language Models for Cross-Modal Remote Physiological Sensing},
	author={Xie, Yiping and Zhao, Bo and Dai, Mingtong and Zhou, Jian-Ping and Sun, Yue and Tan, Tao and Xie, Weicheng and Shen, Linlin and Yu, Zitong},
	booktitle={International Conference on Learning Representations},
	year={2026}
}

@inproceedings{zhao2026phase,
	title={Phase-net: Physics-grounded harmonic attention system for efficient remote photoplethysmography measurement},
	author={Zhao, Bo and Guo, Dan and Cao, Junzhe and Xu, Yong and Zou, Bochao and Tan, Tao and Sun, Yue and Yu, Zitong},
	booktitle={Proceedings of the IEEE/CVF Conference on Computer Vision and Pattern Recognition},
	pages={21198--21207},
	year={2026}
}

@article{bai2018empirical,
	title={An empirical evaluation of generic convolutional and recurrent networks for sequence modeling},
	author={Bai, Shaojie and Kolter, J Zico and Koltun, Vladlen},
	journal={arXiv preprint arXiv:1803.01271},
	year={2018}
}

\end{document}